\documentclass[10pt]{article}
\usepackage[preprint]{tmlr}
\usepackage{amsfonts}
\usepackage{bbm}
\usepackage{mathtools}
\usepackage{tikz}
\usepackage{graphicx}
\usepackage{amsthm}
\usepackage{array}
\usepackage{booktabs}
\usepackage{tabularx}
\usepackage{placeins}
\usepackage{longtable}
\usepackage{caption}
\usetikzlibrary{bayesnet,positioning,shapes, arrows.meta, calc, decorations.pathreplacing, matrix}

\newtheorem{prop}{Proposition}
\newtheorem{lem}{Lemma}
\newtheorem{cor}{Corollary}
\newtheorem{assu}{Assumption}
\newtheorem{defi}{Definition}

\newtheorem{rem}{Remark}

\usepackage{hyperref}

\title{Which ELBO Do We Actually Use? \\
On Posterior \mbox{Factorizations}
in Variational Autoencoders with Gaussian Mixture Priors}

\author{\name Giuliano Taccogna \email giuliano.taccogna@itwm.fraunhofer.de \\
      \addr Fraunhofer Institute for Industrial Mathematics (ITWM)
      \AND
      \name Jochen Fiedler \email jochen.fiedler@itwm.fraunhofer.de \\
      \addr Fraunhofer Institute for Industrial Mathematics (ITWM)
      \AND
      \name Claudia Redenbach \email claudia.redenbach@rptu.de\\
      \addr University of Kaiserslautern-Landau (RPTU)\\
      Department of Mathematics}

\def\month{MM}  
\def\year{YYYY} 
\def\openreview{\url{https://openreview.net/forum?id=XXXX}} 

\begin{document}
\maketitle

\begin{abstract}
Variational autoencoders with Gaussian mixture priors are a standard recipe for deep
clustering. These models often factorize the variational posterior into a continuous and
a discrete part, and the literature contains several ways of doing so. We do not
propose a new model, but compare the objectives that are already in use. For one commonly used family of such factorizations we observe that the \emph{evidence lower bound} (ELBO) decomposition, known for special cases of the family, can be generalized: the objective separates into a part that is common to all of them and a single non-negative gap term depending on the chosen factorization. We classify the single-sample estimators of the papers we survey into three recurring patterns. This confirms and extends a previous observation that the objective actually optimized in some papers belongs to a different factorization than the one stated. We further show that one widely used estimator, including the one of the original VaDE model, is biased with respect to the ELBO of the assumed factorization. We prove, however, that its expectation remains a valid lower bound on the log-likelihood, whereas a previous argument for its validity in fact applies to a different estimator. Furthermore, we provide a theoretical argument that, for mean-field factorizations, the gap term can induce degenerate cluster assignments. Experiments on three benchmark datasets, conducted with fixed hyperparameters across ten random seeds, exhibit behavior consistent with such degeneracy when the latent space is poorly initialized. Apart from isolated runs, this effect disappears given sufficient pretraining.
\end{abstract}

\section{Introduction}
Since \citet{dilokthanakul_deep_2017} and
\citet{jiang_variational_2017}, incorporating a Gaussian Mixture Model (GMM) into the
prior of a variational autoencoder (VAE) has become one of the more popular recipes for
deep clustering. A sizeable body of work builds directly on these two models or
proceeds in the same spirit
\citep{manduchi_deep_2022,manduchi_deep_2021,na_deep_2020,falck_multi-facet_2021,xu_deep_2024,you_tc-vade_2025,courrier_unsupervised_2026,hsieh_cavachon_2024,li_unsupervised_2020,ma_achieving_2022,xu_beyond_2026}.
Given how saturated this literature has become, our aim here is not to propose yet
another model, but to compare the variational objectives that are already in use.

Many of these models extend the latent structure by additional random
variables, but essentially all of them contain a cluster variable $C$, a latent
representation $Z$ and the observation $X$. Throughout this work we therefore
restrict attention to the simplest such model, $C\rightarrow Z\rightarrow X$, which
is the one introduced by \citet{jiang_variational_2017}, in the expectation that
the phenomena we discuss carry over to richer graphs with the obvious
modifications.

Because the standard reparameterization used in Gaussian VAEs does not
apply directly to the categorical variable $C$, these papers typically separate
the continuous and discrete parts of the variational posterior through a
factorization of $q^{Z,C\mid X=x}$. Alternative approaches based on discrete
gradient estimators or continuous relaxations, such as the Gumbel--Softmax trick
\citep{jang_categorical_2017}, are available, but we focus on the
factorization-based approaches that dominate the GMM-prior literature. Within these, we consider a single family, namely
\begin{equation}\label{eq:family_intro}
    q^{Z,C|X=x}=q^{Z|X=x}\,\gamma_x^{C|Z},
\end{equation}
where $q^{Z|X=x}$ is the variational posterior approximating the
intractable model posterior $\mathbb{P}^{Z|X=x}$, typically parameterized by a neural network. For each observation $x$, $\gamma_x^{C|Z}$ is an arbitrary Markov kernel, i.e.\ any measurable function from the latent space $Z$ to a categorical distribution over $C$.

We do not study inference architectures parameterized as $q^{Z,C|X=x}=q^{Z|C,X=x}\,q^{C|X=x}$, such as that of \citet{li_unsupervised_2020}.

Two members of~\eqref{eq:family_intro} account for the large majority of the literature.
First,
    \begin{equation}\label{eq:mean_f_assu}
        q^{Z,C|X=x}=q^{Z|X=x}\,q^{C|X=x},
    \end{equation}
used for example by \citet{jiang_variational_2017,na_deep_2020,falck_multi-facet_2021,xu_deep_2024,you_tc-vade_2025,courrier_unsupervised_2026,hsieh_cavachon_2024,xu_beyond_2026,ma_achieving_2022}. We refer to this as the \emph{mean-field} factorization. Note that $q^{C|X=x}$ is not a single fixed distribution: different parameterizations exist in the literature, which we discuss in Section~\ref{sec:implemented}. Within the family
\eqref{eq:family_intro} this factorization corresponds precisely to choosing a kernel that does not depend on $z$.
Second,
\begin{equation}\label{eq:str_fact}
    q^{Z,C|X=x}=q^{Z|X=x}\,\mathbb{P}^{C|Z},
\end{equation}
where the kernel is set to the model conditional $\mathbb{P}^{C|Z}$, which is available in closed form under a GMM prior. This choice is used, for example, by \citet{dilokthanakul_deep_2017,manduchi_deep_2021,manduchi_deep_2022}. We refer to it as the \emph{structural} factorization.

Our contributions are as follows:
\begin{itemize}
 \item \textbf{An ELBO decomposition with a kernel gap.}
    For the family~\eqref{eq:family_intro}, we decompose the ELBO into a kernel-independent bound and a non-negative \emph{kernel gap} (Proposition~\ref{general:ELBO_decomposition}). This decomposition follows directly from the chain rule for the Kullback-Leibler divergence and has appeared previously, for example in \citet[Eq.~(15)]{jiang_variational_2017} and \citet[Eq.~(5)]{falck_multi-facet_2021} for the Markov kernel $q^{C\mid X=x}$. Our contribution is a general formulation in which the gap is a single scalar defined for \emph{any} kernel in the family.

  \item \textbf{A bound for mean-field kernels.}
    Since the non-negative kernel gap enters the ELBO with a negative sign, optimization might approach a local maximum at which the kernel gap is small.
    We show that the attained kernel gap upper-bounds how much
    $z \mapsto \mathbb{P}^{C\mid Z=z}$ may vary in regions where $q^{Z\mid X=x}$ places mass (Proposition~\ref{prop:small_zind_kernel_gap}). Therefore, a small non-zero gap may reflect a concentrated $q^{Z\mid X=x}$ or non-informative responsibilities $z \mapsto \mathbb{P}^{C\mid Z=z}$, the latter being a degenerate solution.

  \item \textbf{Empirical investigation of the degeneracy.}
    We observe behavior consistent with the degeneracy under limited
    pretraining. With stronger pretraining this behavior diminishes, apart from isolated runs (Section~\ref{emp}).

 \item \textbf{A classification of the single-sample ELBO estimators derived in
    the literature.}
    We show that the single-sample objectives obtained from the derivations in the
    literature fall into three patterns, summarized in Table~\ref{tab:estimator_classification}: (i) a structural factorization is assumed and an
    unbiased estimator of the corresponding ELBO is derived; (ii) a mean-field
    factorization is assumed, but the resulting estimator is unbiased for the ELBO
    under the structural factorization; and (iii) a structural or mean-field factorization is
    assumed, but the resulting estimator is biased with respect to both the
    ELBO under the structural factorization and the corresponding mean-field ELBOs.

    Pattern~(ii) has already been identified by
    \citet{falck_multi-facet_2021}. That work nevertheless retains the mean-field factorization in its inference model and does not use this identity as an argument for or against that choice. Adopting the structural factorization from the outset makes the additional analytical step referred to there as the \emph{VaDE trick} \citep[Section 3.1]{falck_multi-facet_2021} unnecessary.

\item \textbf{A lower-bound guarantee for Pattern (iii).}
    Our main result for Pattern~(iii) is that, despite the bias described above, the expected objective remains a valid lower bound (Proposition~\ref{prop:sandwich}). This, in part, provides a possible explanation for the good empirical performance of \citet{jiang_variational_2017}, whose estimator follows Pattern~(iii). The ``lucky coincidence'' argument of \citet[Appendix~B.1.1]{falck_multi-facet_2021} does not cover this case because it concerns Pattern~(ii).
\end{itemize}

\section{Background}\label{back}
In the following, we provide a brief description of the Bayesian model underlying Variational Deep Embedding \citep{jiang_variational_2017}.

\paragraph{Problem Definition.}
Suppose we are given an i.i.d.\ random sample $(X_1, X_2, \ldots, \allowbreak X_N)$ with realization
$\mathcal{D} = (x_1, x_2, \ldots, x_N)$, where $X_n \in \mathbb{R}^{D}$ for $n \in \{1, 2, \ldots, N\}$.
The goal is to partition the observations $x_1, \ldots, x_N$ into $K$ clusters.

\paragraph{Model.}
VaDE assumes the existence of two i.i.d.\ sets of latent random
variables: the cluster variables $(C_1, C_2, \ldots, C_N)$, with
$C_n \in \{1, 2, \ldots, K\}$, and the latent representations
$(Z_1, Z_2, \ldots, Z_N)$, with $Z_n \in \mathbb{R}^{L}$.
The variable $Z_n \in \mathbb{R}^L$ represents a low-dimensional representation of the original data point $X_n \in \mathbb{R}^D$. Accordingly, in practical applications, one typically has $L \ll D$. We refer to $K$ as the number of
clusters and to $L$ as the latent space dimension. Throughout this paper, we follow the convention of using uppercase letters for random variables and lowercase letters for their realizations.

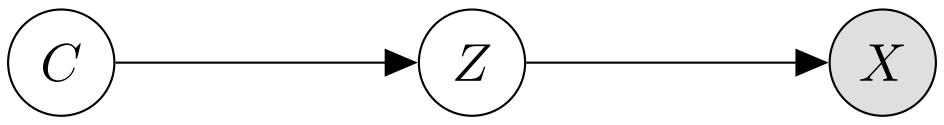
\begin{figure}[h!]
    \centering
    \begin{tikzpicture}
        \node[latent] (C) {$C$};
        \node[latent, right=2cm of C] (Z) {$Z$};
        \node[obs, right=2cm of Z] (X) {$X$};
        \edge{C}{Z};
        \edge{Z}{X};
    \end{tikzpicture}
    \caption{Bayesian network: variables $C$ and $Z$ are latent, and $X$ is observed.}
    \label{fig:czx-bn}
\end{figure}

The Bayesian network in Figure~\ref{fig:czx-bn} represents the conditional dependencies assumed in VaDE.
It follows directly that the joint probability distribution is of the form
\begin{equation}\label{eq:joint_prob}
    \mathbb{P}^{X, Z, C} = \mathbb{P}^{X|Z}\mathbb{P}^{Z|C}\mathbb{P}^{C}.
\end{equation}
Next, we assume a parametric probability distribution $\mathbb{P}_{m, \theta, \pi}^{X, Z, C}$$ = \mathbb{P}^{X|Z}_{m}$$\mathbb{P}^{Z|C}_{\theta}$$\mathbb{P}^{C}_{\pi}$.
For notational simplicity, in the following we use the same symbol for a distribution and its density or probability mass function.

\begin{assu}\label{assu_x_under_z}
    It is assumed that $\mathbb{P}^{X|Z}_{m}$ factorizes over the $D$ observed dimensions. In the literature $\mathbb{P}^{X|Z}_{m}$ usually takes one of the following two forms.

    \emph{(i)} $\mathbb{P}^{X|Z}_{m}$ is a normal
    distribution with isotropic covariance matrix,
    \begin{equation}\label{eq:dec_gauss}
        \mathbb{P}^{X|Z=z}_{m} = N\!\big(\mu_m(z), \sigma_X^{2} I_{D \times D}\big),
    \end{equation}
    where $\sigma_X^{2}>0$ is a fixed hyperparameter.

    \emph{(ii)} $\mathbb{P}^{X|Z}_{m}$ is a multivariate
    Bernoulli distribution,
    \begin{equation}\label{eq:dec_bern}
        \mathbb{P}^{X|Z=z}_{m}
        = \prod_{d=1}^{D}
          \mathrm{Ber}\!\big(\mu_m(z)_d\big),
        \qquad \mu_m(z) \in [0,1]^{D}.
    \end{equation}

    In both cases $\mu_m(z): \mathbb{R}^{L} \rightarrow \mathbb{R}^{D}$ is modeled by an artificial neural network with parameters $m$.

    Other choices are possible: our results in Sections~\ref{sec:family} and~\ref{sec:implemented} do not depend on this choice, which enters only the reconstruction term~\eqref{eq:recon} of the single-sample estimator in Appendix~\ref{app:mc_new_elbo}.
\end{assu}

\begin{assu}\label{assu_gmm}
    It is assumed that $\mathbb{P}^{Z|C}_{\theta}$ and $ \mathbb{P}^{C}_{\pi}$ form a Gaussian Mixture Model with diagonal covariance matrices, that is,
    \begin{equation*}
        \mathbb{P}^{Z|C=c}_{\theta} = N\left(\mu_{\theta_1}(c), \text{diag}(\sigma^2_{\theta_2}(c))\right),
    \end{equation*}
    where $\theta_1 \in \mathbb{R}^{L \times K}$ and $\theta_2 \in \mathbb{R}_{>0}^{L \times K}$ and $\theta := (\theta_1, \theta_2)$. For cluster $c \in \{1, 2, \ldots,K\}$, the $c$-th columns $\mu_{\theta_1}(c)$ and $\sigma_{\theta_2}(c)$ of $\theta_1$ and $\theta_2$ contain the component mean and the vector of marginal standard deviations, respectively, i. e., the covariance matrix of $\mathbb P^{Z|C=c}$ is $\text{diag}\left(\sigma^2_{\theta_2}(c)\right)$, where the square is taken elementwise.

    $\mathbb{P}^{C}_{\pi}$ is modeled as a multinomial distribution $\mathrm{Mult}(1, \pi)$ with a single trial, which is equivalent to a categorical distribution,
    where  $\pi \in (0,1)^K, \|\pi\|_1 = 1$.
\end{assu}

Due to the latent variables $Z$ and $C$, the log-likelihood is usually intractable. Therefore, the variational posterior $q_{\phi}^{Z,C|X}$ is introduced, and we maximize the ELBO, a lower bound on the log-likelihood, to find the model's parameters. It is given by
\begin{equation}\label{eq:ELBO}
    \begin{split}
        &\mathcal{L} := \mathbb{E}_{q_{\phi}^{Z,C|X=x}}\left[\log\frac{\mathbb{P}_{m, \theta, \pi}^{X, Z, C}(x, Z, C)}{q_{\phi}^{Z,C|X=x}}\right]\\
        =&  \log\mathbb{P}_{m, \theta, \pi}^{X=x}+\mathbb{E}_{q_{\phi}^{Z,C|X=x}}\left[\log\frac{\mathbb{P}_{m, \theta, \pi}^{Z, C|X=x}}{q_{\phi}^{Z,C|X=x}}\right] \\
        =& \log\mathbb{P}_{m, \theta, \pi}^{X=x}-D_{\mathrm{KL}}\left(q_{\phi}^{Z,C|X=x}\parallel \mathbb{P}_{m, \theta, \pi}^{Z,C|X=x}\right),
    \end{split}
\end{equation}
where $D_{\mathrm{KL}}(\cdot\parallel\cdot)$ denotes the Kullback-Leibler divergence.

As stated in the introduction, we confine ourselves throughout to the factorization family~\eqref{eq:family_intro}. The conditional variational distribution $q_{\phi}^{Z|X}$ can be modeled in the standard VAE fashion as a parametric family whose parameters are produced by an encoder neural network:
\begin{assu}\label{assu_q_Z_under_X}
    It is assumed that $q^{Z|X}_{\phi}$ is a normal distribution with diagonal covariance matrix, that is,
    \begin{equation*}
        q^{Z|X=x}_{\phi} = N(\mu_{\phi_1}(x), \text{diag}(\sigma^2_{\phi_2}(x))),
    \end{equation*}
    where $\phi := (\phi_1, \phi_2)$.
    The mean $\mu_{\phi_1}(x): \mathbb{R}^{D} \rightarrow \mathbb{R}^{L}$ is modeled by an artificial neural network with parameters $\phi_1$. The standard deviation $\sigma_{\phi_2}(x): \mathbb{R}^{D} \rightarrow \mathbb{R}^{L}_{>0}$ is modeled by an artificial neural network with parameters $\phi_2$.
\end{assu}

For the remainder of the paper, we omit the parameter subscripts when no confusion can arise. The dependence on the parameters will be made explicit whenever it is important.

\section{Properties of the Kernel Family}\label{sec:family}

We record a chain rule that shortens the subsequent proofs. Its proof is given in Appendix~\ref{app:proof:chain}.
\begin{lem}\label{chain_rule_KLDiv}
Let $\mu^{Z,C}$ and $\nu^{Z,C}$ be joint distributions for $(Z, C)$, with continuous $Z$ and $C$ discrete on $\{1,\dots,K\}$. Then
\[
D_{\mathrm{KL}}(\mu^{Z,C}\parallel \nu^{Z,C})=D_{\mathrm{KL}}(\mu^Z\parallel \nu^Z)+\mathbb E_{\mu^Z}\left[D_{\mathrm{KL}}(\mu^{C|Z}\parallel \nu^{C|Z})\right].
\]
\end{lem}

\subsection{A General Decomposition of the ELBO}

The proof of Proposition~\ref{general:ELBO_decomposition} can be found in Appendix~\ref{app:proof:general}. It is a direct consequence of the chain rule in Lemma~\ref{chain_rule_KLDiv}. 
\begin{prop}\label{general:ELBO_decomposition}
    Consider the model of Section~\ref{back} and let $q^{Z,C\mid X=x}$ be an arbitrary
    member of the family~\eqref{eq:family_intro}. Then the ELBO~\eqref{eq:ELBO}
    decomposes as
    \begin{equation*}
        \mathcal L_{\gamma_x^{C|Z}}
        = \mathcal L^{\mathrm{col}} - \Delta_{\gamma_x^{C|Z}},
    \end{equation*}
    where
    \begin{equation*}
        \mathcal L^{\mathrm{col}}
        := \log\mathbb{P}^{X=x}
           - D_{\mathrm{KL}}\!\big(q^{Z\mid X=x}\,\big\|\,\mathbb{P}^{Z\mid X=x}\big)
    \end{equation*}
    is the \emph{collapsed ELBO}. We call
    \begin{equation}\label{eq:kernel_gap}
        \Delta_{\gamma_x^{C|Z}}
        := \mathbb{E}_{q^{Z\mid X=x}}\!\left[
             D_{\mathrm{KL}}\!\big(\gamma_x^{C|Z}\,\big\|\,\mathbb{P}^{C\mid Z}\big)
           \right] \;\geq\; 0
    \end{equation}
    the \emph{kernel gap}. In particular,
    $\mathcal L_{\gamma_x^{C|Z}}\leq\mathcal L^{\mathrm{col}}\leq\log\mathbb{P}^{X=x}$.
\end{prop}

The \emph{kernel gap} carries its name because it is the only part of the objective that depends on the choice of Markov kernel $\gamma_x^{C|Z}$. The name \emph{collapsed ELBO} follows the terminology of collapsed variational
inference \citep{teh_collapsed_2006,kurihara_collapsed_2007},
in which a subset of the latent variables is marginalized analytically before the
variational bound is formed.

An alternative derivation of $\mathcal L^{\mathrm{col}}$ follows precisely this procedure, without changing the underlying generative model. Here, the collapsed variable is $C$: summing it out of~\eqref{eq:joint_prob} yields $\mathbb P^{X,Z}=\mathbb P^{X|Z}\mathbb P^Z$, with the mixture marginal $\mathbb P^Z=\sum_{c=1}^{K}\mathbb P^{C}(c)\mathbb P^{Z|C=c}$
and the corresponding posterior $\mathbb P^{Z|X=x}$. Applying~\eqref{eq:ELBO} to this marginalized model yields exactly $\mathcal L^{\mathrm{col}}$ as defined in Proposition~\ref{general:ELBO_decomposition}. Using Bayes' theorem,
$\log \mathbb P^{Z|X=x}
= \log \mathbb P^{X|Z}(x|Z)
+ \log \mathbb P^Z
- \log \mathbb P^{X=x}$,
we can equivalently write this bound as
\begin{equation}\label{eq:standard_vae}
\mathcal L^{col}=\mathbb E_{q^{Z|X=x}}\left[\log \mathbb P^{X|Z}(x|Z)\right]-D_{KL}\left(q^{Z|X=x}\parallel \mathbb P^Z\right),
\end{equation}
i.\,e., the standard VAE ELBO with a Gaussian mixture prior. This connection provides a familiar reference point for our comparison: all objectives in the family~\eqref{eq:family_intro} share this standard VAE bound, while the kernel gap isolates the additional loss in tightness associated with the chosen kernel.

For the mean-field kernels $\gamma_x^{C|Z}=q^{C\mid X=x}$, Proposition~\ref{general:ELBO_decomposition} recovers the decomposition given in \citet[Eq.~(15)]{jiang_variational_2017} and \citet[Eq.~(5)]{falck_multi-facet_2021}. The statement above extends the decomposition to arbitrary kernels of the family~\eqref{eq:family_intro}.

\subsection{The Minimizing Kernel}\label{sec:optimal_kernel}
\begin{cor}\label{cor:ELBO}
    Fix $x$ and the model parameters, and regard $\Delta_{\gamma_x^{C|Z}}$ as a
    function of the kernel $\gamma_x^{C|Z}$ alone. Then it is minimized, with value $0$,
    if and only if $\gamma_x^{C|Z}=\mathbb{P}^{C\mid Z}$ holds $q^{Z\mid X=x}$-almost
    surely. In this case the ELBO attains the collapsed ELBO,
    \begin{equation}\label{eq:ELBO_decomp}
        \mathcal{L}_{\mathbb{P}^{C\mid Z}}
        = \log\mathbb{P}^{X=x}
          - D_{\mathrm{KL}}\!\big(q^{Z\mid X=x}\,\big\|\,\mathbb{P}^{Z\mid X=x}\big)
        = \mathcal L^{\mathrm{col}}.
    \end{equation}
\end{cor}
\begin{proof}
    Immediate from~\eqref{eq:kernel_gap}, since a Kullback-Leibler divergence vanishes precisely when its arguments agree.
\end{proof}
The structural factorization~\eqref{eq:str_fact} therefore employs exactly the gap-minimizing kernel, for every value of the model parameters.

\subsection{The Minimizing Mean-Field Kernel}\label{sec:zind}

Under the mean-field assumption~\eqref{eq:mean_f_assu} the kernel is
restricted to be $z$-independent. The minimum within this subfamily has been determined
by \citet[Theorem 1]{falck_multi-facet_2021}, whose result we restate in our
notation. We require it in order to locate the single-sample ELBO estimators in
Section~\ref{sec:implemented}. The proof can be found in \citet[Appendix B.1]{falck_multi-facet_2021}.

\begin{prop}[\citealp{falck_multi-facet_2021}, Theorem 1]\label{prop:best_zind_gamma}
Fix $x$ and the model parameters, and regard $\Delta_{\gamma_x^{C|Z}}$ as a function
of the kernel $\gamma_x^{C|Z}$ alone. Suppose further that
$\mathbb{P}^{C\mid Z}(c\mid z)>0$ for all $c\in\{1,\dots,K\}$ and all $z$, and that
\[
a_c := \mathbb E_{q^{Z\mid X=x}}\!\left[\log \mathbb{P}^{C\mid Z}(c\mid Z)\right]
\]
is finite for every $c$. Then, among all kernels $q^{C\mid X=x}$ that do not depend on $z$, the kernel gap $\Delta_{q^{C\mid X=x}}$ of
Proposition~\ref{general:ELBO_decomposition} is minimized by
\begin{equation}\label{eq:GM}
    q_{GM}^{C\mid X=x}
    :=\frac{\exp(a_c)}{\sum_{c'=1}^{K}\exp(a_{c'})},
\end{equation}
with minimal value
\begin{equation}\label{eq:GM-gap}
    \Delta_{q_{GM}^{C\mid X=x}}
=-\log\sum_{c=1}^{K}\exp\!\left(a_c\right).
\end{equation}

\end{prop}

The minimizing mean-field kernel is thus a \emph{normalized geometric
mean} of $\mathbb{P}^{C\mid Z}$ under $q^{Z\mid X=x}$. It differs in general from the
\emph{arithmetic mean} 
\begin{equation}\label{eq:AM}
    q_{AM}^{C\mid X=x}:=\mathbb{E}_{q^{Z\mid X=x}}[\mathbb{P}^{C\mid Z}],
\end{equation}
which \citet[Appendix~A]{jiang_variational_2017} assert to be the minimizing
mean-field kernel. \citet[Appendix~B.1.1]{falck_multi-facet_2021} identify this as a misapprehension.

$q_{AM}^{C\mid X=x}$ and $q_{GM}^{C\mid X=x}$ are the two most commonly used
mean-field kernels in the literature, and, as already observed by
\citet[Appendix~B.1.1]{falck_multi-facet_2021}, their single-sample Monte Carlo
approximations coincide. Since single-sample Monte Carlo approximation is standard in
the field, the two kernels coincide in practice. We return to this in
Section~\ref{sec:implemented}.

\subsection{The Cluster Assignment Rule}\label{sec:cluster_assign}
Once the model has been trained, a rule is needed to assign cluster labels
$c \in \{1, 2, \ldots, K\}$ to samples $x \in \mathbb{R}^{D}$. Such a cluster
assignment rule is less straightforward than one might expect.
\citet{jiang_variational_2017} employ $q_{AM}^{C\mid X=x}$ for this purpose, whereas
\citet{falck_multi-facet_2021} rely on $q_{GM}^{C\mid X=x}$.
\citet{manduchi_deep_2022}, who assume the structural factorization~\eqref{eq:str_fact}, use $\mathbb{P}^{C|Z=z}$ evaluated at a single point $z$ instead. Although we survey only a small portion of the literature,
each of the three papers cited here uses its Markov kernel also for cluster assignment. This reuse, however, requires a separate justification: after training, an assignment distribution should approximate the model's own answer, the posterior
$\mathbb P^{C|X=x}$. In particular, the ordering of the kernel gaps for fixed model and encoder parameters,
\begin{equation*}
    0 = \Delta_{\mathbb{P}^{C\mid Z}}
    \leq \Delta_{q_{GM}^{C\mid X=x}}
    \leq \Delta_{q_{AM}^{C\mid X=x}},
\end{equation*}
does not settle which distribution to use for assignment. We therefore start from the model posterior $\mathbb P^{C|X=x}$ and derive an approximate assignment distribution for a fixed trained model and encoder, without reference to the kernel used during training. The resulting distribution is $q_{AM}^{C\mid X=x}$, coinciding with the rule of \citet{jiang_variational_2017}. Lemma~\ref{lem:cluster_assignment} provides an approximation guarantee for this use.

Using the joint distribution~\eqref{eq:joint_prob}, the posterior
$\mathbb{P}^{C|X}$ can be expressed as follows:
\begin{equation}\label{eq:posterior_C_X}
    \begin{split}
        \mathbb{P}^{C|X=x}
        &= \frac{\mathbb{P}^{C,X}(C, x)}{\mathbb{P}^{X=x}}
         = \int_{z}
           \frac{\mathbb{P}^{X,Z,C}(x, z, C)}
                {\mathbb{P}^{X=x}}\, dz\\
        &= \int_{z}
           \frac{\mathbb{P}^{X|Z}(x|z)\,\mathbb{P}^{Z}(z)}
                {\mathbb{P}^{X=x}}\,
           \frac{\mathbb{P}^{Z|C}(z|C)\,\mathbb{P}^{C}}
                {\mathbb{P}^{Z}(z)}\, dz\\
        &= \int_{z}
           \mathbb{P}^{Z|X}(z|x)\,
           \mathbb{P}^{C|Z=z}\, dz
         = \mathbb{E}_{\mathbb{P}^{Z|X=x}}
           \!\big[\mathbb{P}^{C|Z}\big].
    \end{split}
\end{equation}
While $\mathbb{P}^{C|Z}$ is tractable, $\mathbb{P}^{Z|X}$ is not.
Intuitively, we would like to replace $\mathbb{P}^{Z|X}$ by its
approximation $q^{Z|X}$ and use $q_{AM}^{C\mid X=x}$ as the cluster assignment rule.
To justify this intuition mathematically we require the following definition.

\begin{defi}\label{def:tv_distance}
    Let $P_1$ and $P_2$ be probability distributions on the same
    measurable space. For discrete distributions, the \emph{total variation distance} is defined as
    \begin{equation*}
        \delta(P_1, P_2)
        \coloneqq \frac{1}{2} \sum_{x} \big|f_1(x) - f_2(x)\big|,
    \end{equation*}
    where $f_i$ denotes the probability mass
    function of $P_i$, $i \in \{1,2\}$. In the continuous case, we have
    \begin{equation*}
        \delta(P_1, P_2)
        \coloneqq \frac{1}{2} \int_{x}
        \big|f_1(x) - f_2(x)\big|\, dx,
    \end{equation*}
    where $f_i$ denotes the density of $P_i$,
    $i \in \{1,2\}$.
\end{defi}

Then the following statement holds, whose proof can be found in Appendix~\ref{app:proof:lem:cluster_assignment}.

\begin{lem}\label{lem:cluster_assignment}
    Consider the model of Section~\ref{back} and fix $x$ with $P^X(x)>0$. Assume that
    \begin{equation}\label{eq:kl_bound}
        D_{\mathrm{KL}}\!\big(q^{Z|X=x}
        \,\big\|\, \mathbb{P}^{Z|X=x}\big)
        < 2\epsilon^2
    \end{equation}
    for some $\epsilon > 0$. Then
    \begin{equation}\label{eq:tv_bound}
        \delta\!\big( q_{AM}^{C\mid X=x},\, \mathbb{P}^{C|X=x} \big) < \epsilon,
    \end{equation}
    where $\delta(\cdot,\cdot)$ denotes the total variation distance.
\end{lem}

The hypothesis~\eqref{eq:kl_bound} in Lemma~\ref{lem:cluster_assignment} involves exactly the divergence appearing in
the collapsed ELBO of Proposition~\ref{general:ELBO_decomposition}. Thus, the
accuracy of the rule is governed by a quantity penalized by the training
objective rather than being postulated.

\begin{rem}
If inference is exact, i.e.\ $q^{Z|X=x} = \mathbb{P}^{Z|X=x}$, the assignment
rule $q_{AM}^{C\mid X=x}$ of \citet{jiang_variational_2017} (rederived here)
coincides with the model posterior $\mathbb{P}^{C|X=x}$.
In contrast, the rule $q^{C|X=x}_{\mathrm{GM}}$ of \citet{falck_multi-facet_2021} and the rule $\mathbb{P}^{C|Z=z}$ of \citet{manduchi_deep_2022}, evaluated at a single point $z$, generally do not.
\end{rem}

\paragraph{Approximations.}
In practice, the expectations defining $q_{AM}^{C\mid X=x}$ and $q_{GM}^{C\mid X=x}$ are often approximated by evaluating the respective integrands at the encoder mean $\mu_{\phi_1}(x)$. Both plug-in approximations yield the same assignment rule, $\mathbb{P}^{C\mid Z=\mu_{\phi_1}(x)}$. \citet{manduchi_deep_2022} likewise evaluate
$\mathbb{P}^{C\mid Z}$ at $\mu_{\phi_1}(x)$. Hence, although motivated differently,
$\mathbb{P}^{C\mid Z=\mu_{\phi_1}(x)}$ is the predominant cluster assignment rule in the
literature (see Table~\ref{tab:estimator_classification}), and it is the rule we use for
the evaluation in Section~\ref{emp}. Note that this final substitution is an
implementation convenience and is not covered by Lemma~\ref{lem:cluster_assignment}.

\subsection{A Closer Look at the Mean-Field Kernel Gap}\label{sec:mean-field_gap}

In this section, we attempt to identify the effects of the mean-field
kernel gap. The proof of Proposition~\ref{prop:small_zind_kernel_gap} can be found in
Appendix~\ref{app:proof:small_zind_kernel_gap}.

\begin{prop}\label{prop:small_zind_kernel_gap}
Let $q^{C|X=x}$ denote a general mean-field kernel and let $z'$ denote a
second, independent copy of the integration variable. Then
\begin{equation}\label{eq:jensen_gap_quant}
    \int_{z}q^{Z|X}(z|x)\int_{z'}q^{Z'|X}(z'|x)\,
    \delta\!\left(\mathbb{P}^{C|Z=z},\mathbb{P}^{C|Z'=z'}\right)^{2}dz'dz
    \;\le\;2\,\Delta_{q^{C|X=x}},
\end{equation}
where $\delta(\cdot,\cdot)$ denotes the total variation distance of
Definition~\ref{def:tv_distance}. In particular,
$\Delta_{q^{C|X=x}} = 0$ implies that, for each
$c \in \{1, 2, \ldots, K\}$, the map
$f_c(z) \coloneqq \mathbb{P}^{C|Z}(c|z)$ is constant on $\mathbb{R}^{L}$.
\end{prop}

By the decomposition in
Proposition~\ref{general:ELBO_decomposition}, reducing the kernel gap increases
the ELBO whenever the collapsed ELBO is held fixed. However, joint optimization need not converge towards local maxima with small $\Delta_{q^{C\mid X=x}}$: the kernel gap is but one term of the full objective, and the encoder, decoder, and mixture parameters are updated simultaneously.

Suppose optimization approaches a local maximum of the ELBO at which
$\Delta_{q^{C\mid X=x}}$ is small. Proposition~\ref{prop:small_zind_kernel_gap}
then makes explicit what this requires of the model: on average under
$q^{Z\mid X=x}$, the map $f_c(z)$ must vary little across the region where
$q^{Z\mid X=x}$ places mass. 
Two mechanisms might produce this: a strongly concentrated $q^{Z|X=x}$, or maps $f_c$ that are nearly constant across the region occupied by the encodings of all data points.
Combined with the cluster assignment rule of
Section~\ref{sec:cluster_assign}, the latter corresponds to a degenerate solution
in which all samples receive nearly identical soft cluster assignments.

Proposition~\ref{prop:small_zind_kernel_gap} concerns \emph{attained} gap values
rather than optimization dynamics, so it does not by itself say when the
degenerate case should be expected. The following heuristic consideration
suggests one candidate. Of the two mechanisms identified above, flattening $f_c(z)$
can be achieved through the mixture parameters alone and lowers
$\Delta_{q^{C\mid X=x}}$ for every $x$ simultaneously. The benign mechanism, by
contrast, requires $q^{Z\mid X=x}$ to place its mass close to a single component
and hence involves the encoder as well. The two routes may therefore not be
equally accessible when joint training begins, and which of them is accessible
depends, among other things, on how well the latent representations $z$ are already
separated into groups. Since this is in turn influenced by the length of pretraining, we conjecture that the mean-field kernel gap may partly
explain the observation of \citet[Section 4.2]{jiang_variational_2017} that
VaDE can become trapped in an undesirable local optimum or saddle point early in
training, which they mitigate by pretraining.
We stress that this is a conjecture about the optimization path
and is not implied by Proposition~\ref{prop:small_zind_kernel_gap}. We adopt
the pretraining duration as the experimental variable because it is the quantity
in this conjecture that is directly under our control (see Section~\ref{emp}).

\section{Single-Sample ELBO Estimators Derived in the Literature}\label{sec:implemented}

We now turn from the objectives as written to the objectives as computed.
To this end, we first introduce an alternative representation of the ELBO. Substituting \eqref{eq:family_intro} into \eqref{eq:ELBO} and using \eqref{eq:joint_prob}, we obtain
\begin{equation}\label{eq:ELBO_terms}
    \begin{split}
    &\mathcal L_{\gamma_x^{C|Z}} = \mathbb{E}_{q^{Z|X=x}\gamma_x^{C|Z}}\big[\log\frac{\mathbb{P}^{X,Z,C}(x, Z, C)}{q^{Z|X=x}\gamma_x^{C|Z}}\big]\\
      &=\mathbb{E}_{q^{Z|X=x}}\big[\log\mathbb{P}^{X|Z}(x|Z)\big]
       + \mathbb{E}_{q^{Z|X=x}\gamma_x^{C|Z}}\left[\log \mathbb{P}^{Z|C}\right]\\
      &+ \mathbb{E}_{q^{Z|X=x}\gamma_x^{C|Z}}\left[\log\mathbb{P}^{C}\right]
      - \mathbb{E}_{q^{Z|X=x}}\left[\log q^{Z|X=x}\right]
      - \mathbb{E}_{q^{Z|X=x}\gamma_x^{C|Z}}\left[\log\gamma_x^{C|Z}\right].
    \end{split}
\end{equation}

Throughout this section we consider Monte Carlo approximations based on a
\emph{single} sample, $S=1$, since this is the setting most commonly encountered in
practice (see Table \ref{tab:estimator_classification}). Implementations with $S>1$ are certainly conceivable, and for
\citet{dilokthanakul_deep_2017}, for instance, $S=10$ was tested alongside $S=1$.

To derive the Monte Carlo approximations we employ the reparameterization trick introduced
by~\citet{kingma_auto-encoding_2014}. The latent
variable $z\sim q^{Z|X=x}_{\phi}$ is expressed as a
deterministic transformation of an auxiliary noise variable
\[
  z = g_{\phi, x}(\epsilon), \qquad \epsilon \sim p^{E} := N(0, I_{L\times L}),
\]
where $g_{\phi, x}$ is differentiable with respect to the parameters
$\phi$. For the Gaussian variational posterior of Assumption~\ref{assu_q_Z_under_X},
the transformation takes the form
\begin{equation}\label{eq:repara_func}
  g_{\phi, x}(\epsilon) := \mu_{\phi_1}(x) + \sigma_{\phi_2}(x) \circ \epsilon,
\end{equation}
where $\circ$ denotes elementwise multiplication.

We write $\hat{\mathcal L}^{\mathrm{col}}$ for the one-sample estimator of
$\mathcal L^{\mathrm{col}}$ derived in Appendix~\ref{app:mc_new_elbo}.

\subsection{Pattern (i): Structural Factorization --- Unbiased Estimator of $\mathcal L^{\mathrm{col}}$}\label{pattern_1}

Under the structural factorization~\eqref{eq:str_fact}, the objective is
$\mathcal{L}_{\mathbb{P}^{C\mid Z}} = \mathcal L^{\mathrm{col}}$ by Corollary~\ref{cor:ELBO}, and the estimator obtained by
substituting a single sample $z=g_{\phi,x}(\epsilon)$ into every term is
unbiased, since all terms are expectations under $q^{Z| X=x}$ of functions of
$z$ alone (Appendix~\ref{app:mc_new_elbo}).

\subsection{Pattern (ii): Mean-Field Factorization --- Unbiased Estimator of $\mathcal L^{\mathrm{col}}$}\label{pattern_2}

We treat $q_{GM}^{C\mid X=x}$ and $q_{AM}^{C\mid X=x}$ as a single case here,
since, as recalled in Section~\ref{sec:zind}, their single-sample Monte Carlo
approximations coincide \citep[Appendix~B.1.1]{falck_multi-facet_2021}. In both
cases the single-sample kernel estimator is
\begin{equation}\label{eq:qc_approx}
    \gamma_x^{C|Z} = q^{C| X=x}\;\approx\;\mathbb{P}^{C| Z=g_{\phi,x}(\epsilon)}.
\end{equation}

\begin{prop}\label{prop:unbiased_mf}
Suppose that the mean-field factorization~\eqref{eq:mean_f_assu} holds
and that $\gamma_x^{C|Z}$ in~\eqref{eq:ELBO_terms} is replaced by~\eqref{eq:qc_approx}.
Assume further that every expectation with respect to $q^{Z\mid X=x}$
in~\eqref{eq:ELBO_terms} is estimated using the \textbf{same single sample} $z = g_{\phi,x}(\epsilon)$ as in~\eqref{eq:qc_approx} (except for
the term $\mathbb{E}_{q^{Z|X=x}}\left[\log q^{Z|X=x}\right]$, which is evaluated analytically). Then the resulting objective coincides pointwise with $\hat{\mathcal{L}}^{\mathrm{col}}(\epsilon)$ and is therefore an unbiased estimator of the collapsed ELBO $\mathcal{L}^{\mathrm{col}}$.
\end{prop}

The claim follows from a term-by-term comparison with the
estimator derived in Appendix~\ref{app:mc_new_elbo}. Closely related derivations appear in
\citet[Appendices~B.1.1, C.1, and~C.2]{falck_multi-facet_2021}.
In particular, their single-sample expression in Eq.~(35) estimates the
bound in Eq.~(36), which is $\mathcal L^{\mathrm{col}}$ in our notation.

Although Proposition~\ref{prop:unbiased_mf} is largely a restatement of
the derivations in \citet{falck_multi-facet_2021}, the conclusions we draw
from it differ. Our conclusion concerns the choice of factorization.
Pattern~(ii) yields exactly $\hat{\mathcal L}^{\mathrm{col}}(\epsilon)$,
the estimator obtained under the structural factorization in Pattern~(i).
Thus, we can obtain the same estimator by adopting the structural
factorization from the outset, without imposing the mean-field assumption
and analytically minimizing the kernel gap over $q^{C\mid X=x}$
(Proposition~\ref{prop:best_zind_gamma}).
\citet{falck_multi-facet_2021} do not draw this conclusion.

Instead, \citet{falck_multi-facet_2021} emphasize that the single-sample
ELBO estimators for $q_{GM}^{C\mid X=x}$ and $q_{AM}^{C\mid X=x}$
coincide in Pattern~(ii). They argue that this ``lucky coincidence''
validates the empirical results of \citet{jiang_variational_2017} \citep[Appendix~B.1.1]{falck_multi-facet_2021}.
However, \citet{jiang_variational_2017} implement Pattern~(iii), which we introduce in the next subsection. We found no treatment of Pattern~(iii) in either the paper by \citet{falck_multi-facet_2021} or its associated code. Thus, to the best of our knowledge, their argument does not support this conclusion. We return to the question of what might explain the empirical results of  \citet{jiang_variational_2017} after analyzing Pattern~(iii).

\subsection{Pattern (iii): Structural/Mean-Field Factorization --- A Biased Estimator}\label{pattern_3}
Pattern~(iii) differs from Patterns~(i) and~(ii) not in the choice of factorization, but in the treatment of the second term in~\eqref{eq:ELBO_terms}. Indeed, by the same reasoning as for Patterns~(i) and~(ii), $q_{GM}^{C\mid X=x}$, $q_{AM}^{C\mid X=x}$, and the structural kernel $\mathbb{P}^{C\mid Z}$ also coincide in Pattern~(iii). As above, all three cases ultimately reduce to using the kernel $\mathbb{P}^{C\mid Z=g_{\phi,x}(\epsilon)}$, either approximately via~\eqref{eq:qc_approx} or exactly. Nevertheless, we consider Pattern~(iii) in the context of factorizations because, as we show in this section, the properties of an ELBO with a mean-field kernel discussed in Section~\ref{sec:mean-field_gap} carry over to Pattern~(iii).

In this pattern, the second term in~\eqref{eq:ELBO_terms} is treated as follows. With $\gamma_x^{C\mid Z}=\mathbb{P}^{C\mid Z=g_{\phi,x}(\epsilon)}$, the factor $\mathbb{P}^{C\mid Z=g_{\phi,x}(\epsilon)}$ is pulled out of the expectation with respect to $p^E$, and the remaining expectation is evaluated analytically. The term in question reads
\begin{equation}\label{eq:appC_term}
    \begin{split}
        &\mathbb{E}_{q^{Z|X=x}\mathbb{P}^{C| Z=g_{\phi,x}(\epsilon)}}\left[\log \mathbb{P}^{Z|C}\right]\\
         =&  \mathbb{E}_{p^{E}}\left[\sum_{c=1}^{K} \mathbb{P}^{C|Z}(c|g_{\phi,x}(\epsilon))\log \mathbb{P}^{Z| C}(g_{\phi,x}(E)|c)\right]\\
        =  &\sum_{c=1}^{K} \mathbb{P}^{C|Z}(c|g_{\phi,x}(\epsilon))\underbrace{\mathbb{E}_{p^{E}}\left[\log \mathbb{P}^{Z| C}(g_{\phi,x}(E)|c)\right]}_{\text{calculated analytically}},
    \end{split}
\end{equation}
where $\epsilon \sim p^{E}$. The Monte Carlo sample
and the analytic integral are thereby decoupled, i.e.\ the same latent variable is
treated as random in one factor and as integrated out in the other. All remaining terms of the ELBO in~\eqref{eq:ELBO_terms} are calculated as described in Appendix \ref{app:mc_new_elbo}. Writing $\hat{\mathcal{L}}_{\mathrm{an}}$ (with \emph{an} referring to the analytic evaluation above)
for the resulting estimator, we obtain
the following result, whose proof is given in
Appendix~\ref{app:proof:lem:mc}.
    \begin{lem}\label{lem:expectation_mc_extra}
        The estimator $\hat{\mathcal L}_{\mathrm{an}}$ can be written as
        \begin{equation}\label{eq:bias_def}
        \hat{\mathcal L}_{\mathrm{an}}(\epsilon)
        = \hat{\mathcal L}^{\mathrm{col}}(\epsilon) - \Delta_{MC}(\epsilon).
    \end{equation}
    The discrepancy term $\Delta_{MC}$ in~\eqref{eq:bias_def} is given by
    \begin{equation*}
        \begin{split}
            \Delta_{MC}(\epsilon)
            &= \sum_{c=1}^{K}
              \mathbb{P}_{\theta,\pi}^{C|Z}\!\big(c\,\big|\,
              g_{\phi,x}(\epsilon)\big)
              \Bigg[
              \sum_{l=1}^{L}
              \frac{\big(\mu_{\theta_1}(c)\big)_l
                    - \big(\mu_{\phi_1}(x)\big)_l}
                   {\big(\sigma^2_{\theta_2}(c)\big)_l}\,
              \big(\sigma_{\phi_2}(x)\big)_l\,\epsilon_l\\
            &\quad + \frac{1}{2}\sum_{l=1}^{L}
              \frac{\big(\sigma^2_{\phi_2}(x)\big)_l}
                   {\big(\sigma^2_{\theta_2}(c)\big)_l}\,
              (1 - \epsilon_l^2)
              \Bigg].
        \end{split}
    \end{equation*}
Furthermore,
    \begin{align*}
        &\mathbb{E}_{p^{E}}\!\big[\Delta_{MC}(E)\big]
        = \sum_{c=1}^{K} \operatorname{Cov}_{p^{E}}\left(\mathbb{P}^{C|Z}(c|g_{\phi,x}(E)), \log \mathbb{P}^{Z|C}(g_{\phi,x}(E)|c)\right).
    \end{align*}
    Here, $\operatorname{Cov}_{p^{E}}$ denotes the covariance with respect to $p^{E}$, and the vectors
    $\mu_{\theta_1}(c) \in \mathbb{R}^L$, $\sigma_{\theta_2}(c) \in \mathbb{R}^L_{>0}$, $\mu_{\phi_1}(x) \in \mathbb{R}^L$,
    and $\sigma_{\phi_2}(x) \in \mathbb{R}^L_{>0}$ are described in Assumptions~\ref{assu_gmm} and~\ref{assu_q_Z_under_X}.
    We use $y_l$ and $(y)_l$ interchangeably to denote the $l$-th
    component of a vector $y \in \mathbb{R}^{L}$.
\end{lem}

From the above lemma it follows directly that the expectation of $\hat{\mathcal L}_{\mathrm{an}}(\epsilon)$ is given by
\begin{align*}
        \mathbb{E}_{p^{E}}\left[\hat{\mathcal L}_{\mathrm{an}}(E)\right]
        = \mathcal L^{\mathrm{col}} - \sum_{c=1}^{K} \operatorname{Cov}_{p^{E}}\left(\mathbb{P}^{C|Z}(c|g_{\phi,x}(E)), \log \mathbb{P}^{Z|C}(g_{\phi,x}(E)|c)\right).
    \end{align*}
The discrepancy from the collapsed ELBO $\mathcal{L}^{\mathrm{col}}$ is a sum of covariances between
the responsibility $\mathbb{P}^{C\mid Z}$ and the component log-likelihood
$\log\mathbb{P}^{Z\mid C}$, and is nonzero in general. It follows that
$\hat{\mathcal{L}}_{\mathrm{an}}$ is not an unbiased estimator of $\mathcal{L}^{\mathrm{col}}$,
which, by Corollary~\ref{cor:ELBO}, is the ELBO under the structural factorization
\eqref{eq:str_fact}. Furthermore, the covariance term also differs in general from
$\Delta_{q_{GM}^{C\mid X=x}}$ and $\Delta_{q_{AM}^{C\mid X=x}}$, which implies that
$\hat{\mathcal{L}}_{\mathrm{an}}$ is not an unbiased estimator of either of the mean-field ELBOs
$\mathcal{L}_{q_{GM}^{C\mid X=x}}$ and $\mathcal{L}_{q_{AM}^{C\mid X=x}}$.

In the next proposition, we show that the expected objective remains a valid
lower bound. The proof of Proposition~\ref{prop:sandwich} can be found in Appendix~\ref{app:proof:prop:sandwich}.
\begin{prop}\label{prop:sandwich}
Let $z'$ denote a second, independent copy of the integration variable. Then
\begin{align*}
&\mathbb{E}_{p^{E}}\left[\Delta_{MC}(E)\right]
= \int_{z}q^{Z|X}(z|x)\int_{z'}q^{Z'|X}(z'|x) D_{\mathrm{KL}}\left( \mathbb{P}^{C|Z=z}||\mathbb{P}^{C|Z'=z'}\right)dz'dz\\
=& \Delta_{q_{GM}^{C\mid X=x}}
        +\int_{z}q^{Z|X}(z|x)
        D_{\mathrm{KL}}\left(
            \mathbb{P}^{C|Z=z}||
            q_{GM}^{C\mid X=x}
        \right)dz 
    \ge \Delta_{q_{GM}^{C\mid X=x}} \ge 0.
\end{align*}
In particular,
\begin{align*}
    &\mathbb{E}_{p^{E}}\left[\hat{\mathcal L}_{\mathrm{an}}(E)\right]
    = \mathcal L^{\mathrm{col}} -  \mathbb{E}_{p^{E}}\left[\Delta_{MC}(E)\right]\\
    \le&\mathcal L^{\mathrm{col}} - \Delta_{q_{GM}^{C\mid X=x}}
    =\mathcal L_{q_{GM}^{C\mid X=x}}
    \le \mathcal L^{\mathrm{col}} \leq\log\mathbb{P}^{X=x}.
\end{align*}
\end{prop}

We can now revisit the question left open in Section~\ref{pattern_2}: what may explain the good empirical performance reported by \citet{jiang_variational_2017}? Proposition~\ref{prop:sandwich} shows that the Pattern~(iii) estimator remains a valid lower bound on the log-likelihood in expectation.
Our experiments in Section~\ref{emp} further indicate that, with sufficient pretraining, choosing between the Pattern~(iii) estimator and $\hat{\mathcal L}^{\mathrm{col}}(\epsilon)$ has little effect on clustering performance in the tested settings. Together, these findings offer a possible explanation for Jiang et al.'s good empirical performance, rather than a validation of their original experimental results.

A version of Proposition~\ref{prop:small_zind_kernel_gap} for $\mathbb{E}_{p^{E}}\!\left[\Delta_{\mathrm{MC}}(E)\right]$ follows directly from Proposition~\ref{prop:sandwich}. The proof is given in Appendix~\ref{app:proof:cor:small_delta_pattern_3}.

\begin{cor}\label{cor:small_delta_pattern_3}
    Let $z'$ denote a second, independent copy of the integration variable. Then
    \begin{align*}
        &\int_{z}q^{Z|X}(z|x)\int_{z'}q^{Z'|X}(z'|x) \delta\left( \mathbb{P}^{C|Z=z},\mathbb{P}^{C|Z'=z'}\right)^2dz'dz\\
        \le& \frac{1}{2}\int_{z}q^{Z|X}(z|x)\int_{z'}q^{Z'|X}(z'|x) D_{\mathrm{KL}}\left( \mathbb{P}^{C|Z=z}||\mathbb{P}^{C|Z'=z'}\right)dz'dz\\
         =&\frac{1}{2}\mathbb{E}_{p^{E}}\left[\Delta_{MC}(E)\right],
    \end{align*}
    where $\delta(\cdot,\cdot)$ denotes the total variation distance of Definition~\ref{def:tv_distance}. In particular, $\mathbb{E}_{p^{E}}\left[\Delta_{MC}(E)\right] = 0$ implies that, for each $c \in \{1, 2, \ldots, K\}$, the map $f_c(z) \coloneqq \mathbb{P}^{C|Z}(c|z)$ is constant on $\mathbb{R}^{L}$.
\end{cor}

By Corollary~\ref{cor:small_delta_pattern_3}, the conjecture discussed in Section~\ref{sec:mean-field_gap} also carries over to $\mathbb{E}_{p^{E}}\!\left[\Delta_{\mathrm{MC}}(E)\right]$.

\subsection{Other Patterns}\label{sec:other}

Further ways of implementing the ELBO doubtless exist. We restrict ourselves to
the three patterns discussed above, as they are the most relevant for our
analysis. For completeness, we mention one additional variant. \citet{ma_achieving_2022} formally assumes the
mean-field factorization $q^{Z,C|X=x}=q^{Z|X=x}q^{C|X=x}$ and then approximates $q^{C|X=x}$ by a quantity $q^{C|Z}$ modeled by a separate neural network. Parameterizing $q^{C|Z}$ by a neural network was also proposed by \citet{dilokthanakul_deep_2017}, who, following a reviewer's comment, replaced it by the exact kernel $\mathbb{P}^{C| Z}$.

\subsection{Classification of the Literature}
Table~\ref{tab:estimator_classification} summarizes the estimator patterns,
Monte Carlo sample counts, and cluster-assignment rules identified in the
literature. The evidence supporting these classifications is provided in
Appendix~\ref{class_evid}.

\begin{table}[tbp]
\centering
\begingroup
\setlength{\tabcolsep}{4pt}
\renewcommand{\arraystretch}{1.15}

\caption{Classification of the estimators and cluster-assignment rules used in
the literature. Pattern~(i) assumes the structural factorization and produces an
unbiased estimator of the collapsed ELBO. Pattern~(ii) starts from a
mean-field factorization but produces an unbiased estimator of the collapsed
ELBO. Pattern~(iii) assumes the structural or a mean-field factorization and produces an estimator biased with respect to both the collapsed and corresponding mean-field ELBOs.}
\label{tab:estimator_classification}

\begin{tabularx}{\textwidth}{
    @{}
    >{\raggedright\arraybackslash}X
    >{\raggedright\arraybackslash}p{0.25\textwidth}
    >{\centering\arraybackslash}p{0.10\textwidth}
    >{\raggedright\arraybackslash}p{0.29\textwidth}
    @{}
}
\toprule
Paper & Pattern & MC (S) & Cluster assignment rule \\
\midrule

\citet{manduchi_deep_2022}
& (i)
& 1
& $\mathbb{P}^{C|Z=\mu_{\phi_1}(x)}$ \\

\citet{falck_multi-facet_2021}
& (ii)
& 1
& $\mathbb{P}^{C|Z=\mu_{\phi_1}(x)}$ \\

\citet{hsieh_cavachon_2024}
& (ii)
& 1
& Unclassified \\

\citet{manduchi_deep_2021}
& (iii) Structural factorization
& 1
& $\mathbb{P}^{C\mid Z=z}, z \sim q^{Z|X=x}$ \\

\citet{dilokthanakul_deep_2017}
& (iii) Structural factorization
& 1/10
& $\mathbb{P}^{C|Z=\mu_{\phi_1}(x)}$ \\

\citet{na_deep_2020}
& (iii) Mean-field factorization
& 1
& Separate classifier \\

\citet{jiang_variational_2017}
& (iii) Mean-field factorization
& 1
& $\mathbb{P}^{C|Z=\mu_{\phi_1}(x)}$ \\

\citet{xu_deep_2024}
& (iii) Mean-field factorization
& 1
& $\mathbb{P}^{C|Z=\mu_{\phi_1}(x)}$ \\

\citet{xu_beyond_2026}
& (iii) Mean-field factorization
& 1
& $\mathbb{P}^{C|Z=\mu_{\phi_1}(x)}$ \\

\citet{courrier_unsupervised_2026}
& (iii) Mean-field factorization if $S=1$; otherwise unclassified
& Un- classified
& Unclassified \\

\citet{you_tc-vade_2025}
& Unclassified mean-field factorization
& Un- classified
& $\mathbb{P}^{C\mid Z=z},  z \sim q^{Z|X=x}$ \\

\bottomrule
\end{tabularx}

\endgroup
\end{table}

\section{Empirical Investigation}\label{emp}
In Section~\ref{sec:mean-field_gap}, motivated by Proposition~\ref{prop:small_zind_kernel_gap}, we formulated a conjecture about the optimization behavior of mean-field kernels. Based on Corollary~\ref{cor:small_delta_pattern_3}, we extended this conjecture to Pattern~(iii). Here, we empirically investigate whether the observed behavior is consistent with this conjecture.

The code will be released upon acceptance.

\subsection{Setup}\label{sec:setup}

\paragraph{Data and Model.}
We use MNIST ($N=70{,}000$, $D=784$, $K=10$), Reuters-10k ($N=10{,}000$, $D=2{,}000$, $K=4$) and HHAR
($N=10{,}299$, $D=561$, $K=6$), with the Bernoulli decoder~\eqref{eq:dec_bern} for
MNIST and the Gaussian decoder~\eqref{eq:dec_gauss} otherwise. In the Gaussian case we set $\alpha=1/\sigma_X^{2}$ as in Remark~\ref{rem:alpha} in Appendix~\ref{app:mc_new_elbo}. We set $K$ to the number of ground-truth classes.

\begin{rem}[Bernoulli decoder for MNIST]
\label{rem:mnist_bernoulli}
The Bernoulli decoder~\eqref{eq:dec_bern} defines a proper likelihood for
binary observations \(x\in\{0,1\}^{D}\). For the normalized, non-binarized
version of MNIST used here, however, the observations lie in
\([0,1]^{784}\). Evaluating the Bernoulli log-probability expression on these
fractional pixel values therefore no longer corresponds to the log-likelihood
of a coherent probabilistic model.

This common practice in the VAE literature was studied in detail by
\citet{loaiza-ganem_continuous_2019}, who introduced the
\emph{continuous Bernoulli} distribution as a normalized distribution on
\([0,1]\). They further showed that, for data in \([0,1]^D\), the conventional objective with Bernoulli decoder is a lower bound on the continuous Bernoulli ELBO and hence also on the
continuous Bernoulli marginal log-likelihood.

Our theoretical results apply to any properly specified decoder and therefore
also to the continuous Bernoulli decoder. In the experiments, however, we
retain the conventional Bernoulli objective to follow common
practice in the VaDE literature
(\citealp[Section 4.2]{jiang_variational_2017},
\citealp[Table 3]{falck_multi-facet_2021},
\citealp[\href{https://github.com/lauramanduchi/DC-GMM}
{\texttt{main.py}}, lines 166--168]{manduchi_deep_2021},
\citealp[\href{https://github.com/byeonghu-na/vae-pu/tree/main}
{\texttt{model.py}}, lines 232--234]{na_deep_2020}).
All variants compared on MNIST use exactly the
same Bernoulli reconstruction term~\eqref{eq:binary_recon}. Thus, the controlled experimental
factor remains the choice of kernel.

The empirical conclusions for MNIST should nevertheless be understood as
conditional on this decoder convention. An investigation using the properly
normalized continuous Bernoulli ELBO is beyond the scope of the present work.
\end{rem}

\paragraph{Hyperparameters.}
Because our focus is on comparing kernels, we fix a single hyperparameter
configuration per dataset and vary only the kernel and the pretraining duration.
For Reuters-10k, HHAR, and MNIST we adopt the settings of
\citet{jiang_variational_2017}, with two exceptions for MNIST: we increase the
batch size from 100 to 512 and train for 100 instead of $3{,}000$ epochs, as the
original schedule would be prohibitively expensive. The exact configurations are
listed in Appendix~\ref{app:hyper}. We evaluate each experimental setting using 10 random seeds.

\paragraph{Kernels Compared in the Experiment.}
We briefly describe how we implement the ELBO estimators introduced in the preceding sections (Sections~\ref{sec:zind} and~\ref{sec:implemented}).

Patterns~(i) and~(ii) yield the same single-sample ELBO estimator, $\hat{\mathcal L}^{\mathrm{col}}$, which is implemented exactly as described in Appendix~\ref{app:mc_new_elbo}. We denote this implementation by \textsc{STR}, reflecting its interpretation as an unbiased estimator of the ELBO $\mathcal L^{\mathrm{col}}$ under the structural factorization (Corollary~\ref{cor:ELBO}). The single-sample ELBO estimator of Pattern~(iii) is given by $\hat{\mathcal L}_{\mathrm{an}}=\hat{\mathcal L}^{\mathrm{col}}-\Delta_{MC}$. We implement this additive decomposition directly and refer to the resulting variant as \textsc{AN}. Relative to \textsc{STR}, this variant introduces the partial analytical averaging described in Section~\ref{pattern_3}, generally yielding a biased estimator of $\mathcal L^{\mathrm{col}}$.

Because the conjecture investigated here (Section~\ref{sec:mean-field_gap}) applies not only to \textsc{AN}, but in particular to mean-field kernels, we additionally investigate implementations of $q^{C|X=x}_{AM}$ and $q^{C|X=x}_{GM}$ that do not rely on single-sample estimation and therefore do not coincide.
$q^{C|X=x}_{AM}$ cannot be calculated analytically. At each optimization step, we therefore draw $S_{MF} > 1$ latent samples $z^{(s)}=g_{\phi,x}(\epsilon^{(s)})$ \emph{independently} of the single sample used in the remaining ELBO terms and define
\begin{align*}
  &\hat q^{C|X=x}_{AM}(\epsilon^{(1:S_{MF})}):=\frac{1}{S_{MF}}\sum_{s=1}^{S_{MF}}\mathbb{P}^{C\mid Z= g_{\phi,x}(\epsilon^{(s)})},
\end{align*}
where we fix $S_{MF}=64$. $q^{C|X=x}_{GM}$ has a closed-form solution, which we implement as presented in Appendix~\ref{app:GM_analytical}.
Similarly to \textsc{AN}, these implementations follow the additive structure of Proposition~\ref{general:ELBO_decomposition}. We approximate $\Delta_{\gamma_x^{C|Z}}$ using the same Monte Carlo sample used to estimate the remaining ELBO terms:
\begin{equation*}
    \Delta_{\gamma_x^{C|Z}} = \mathbb{E}_{q^{Z\mid X=x}}\!\left[
             D_{\mathrm{KL}}\!\big(\gamma_x^{C|Z}\,\big\|\,\mathbb{P}^{C\mid Z}\big)
           \right] \approx D_{\mathrm{KL}}\!\big(\gamma_x^{C|Z=z}\,\big\|\,\mathbb{P}^{C\mid Z=z}\big),
\end{equation*}
and refer to these variants as \textsc{AM} and \textsc{GM}, respectively.

We emphasize that \textsc{AM} is included solely to test the conjecture in Section~\ref{sec:mean-field_gap}, rather than as a practical training objective. Its computation requires $S_{MF}$ additional evaluations of $\mathbb{P}^{C\mid Z}$ per optimization step and retention of the corresponding gradients. Moreover, the nonlinearity of the Kullback--Leibler divergence introduces an upward bias in the estimated kernel gap:
\begin{align*}
    &\mathbb E_{p(E^{(1:S_{MF})})}\left[
        \Delta_{\hat q^{C|X=x}_{AM}(E^{(1:S_{MF})})}
    \right]\\
    &\qquad = \Delta_{q^{C|X=x}_{AM}}
    + \mathbb E_{p(E^{(1:S_{MF})})}\left[
        D_{\mathrm{KL}}\left(
            \hat q^{C|X=x}_{AM}(E^{(1:S_{MF})})
            \|q^{C|X=x}_{AM}
        \right)
    \right].
\end{align*}
The derivation is provided in Appendix~\ref{app:bias_AM}. Accordingly, we use \textsc{AM} only as a representative approximation and do not explore other values of $S_{MF}$. Its results should therefore be interpreted with caution.

Because we adopt the additive structure for \textsc{AM}, \textsc{GM}, and \textsc{AN}, all four variants, including \textsc{STR}, share exactly the same $\hat{\mathcal L}^{\mathrm{col}}$ and differ only in their estimators of the kernel gaps $\Delta_{\hat q^{C|X}_{AM}}$ and $\Delta_{q_{GM}^{C|X}}$, or of the quasi-kernel gap $\Delta_{MC}$. For simplicity, we collectively denote these (quasi-)kernel gap estimators by $\hat \Delta_{\gamma}$ in the following.

For \textsc{AN}, the decision to use this additive structure yields an implementation that, although analytically equivalent to those commonly encountered in the literature, differs from them term by term. For \textsc{GM}, retaining the additive structure introduces Monte Carlo sampling that could otherwise be avoided (see Appendix~\ref{app:alter_rep:gm}). We nevertheless use the additive implementation for all kernels because it makes both components of the optimized objective directly observable: $\hat{\mathcal L}^{\mathrm{col}}$ and $\hat \Delta_{\gamma}$.

\paragraph{Pretraining.}
As explained in Section~\ref{sec:mean-field_gap}, we treat the pretraining duration as the main experimental variable. Accordingly, we vary the number of pretraining epochs over
\[
  P\in\{1,\,10,\,50,\,300\}.
\]
We deviate from \citet{jiang_variational_2017} in one respect: instead of using a stacked autoencoder trained layer by layer, we pretrain a \emph{plain} autoencoder end to end using the reconstruction loss. This choice yields a single, unambiguous measure of pretraining duration, which a layerwise schedule does not provide. After pretraining, we follow \citet{jiang_variational_2017} and initialize $\{\mu_{\theta_1}(c), \sigma^2_{\theta_2}(c), \pi_c\}_{c=1}^{K}$ using a diagonal GMM fitted to the latent representations $z$.

This deviation does not compromise the comparison because we make no claim of state-of-the-art performance, and all kernels use the \emph{same} pretraining checkpoint for each seed and each value of $P$. We report absolute performance values to make any performance loss relative to stacked-autoencoder pretraining transparent.

\paragraph{Diagnostics and Evaluation.}
As explained in Section~\ref{sec:mean-field_gap}, a small $\hat \Delta_{\gamma}$ alone is ambiguous and does not necessarily indicate that
$f_c(z) = \mathbb{P}^{C|Z}(c|z)$ is nearly constant for
$c \in \{1, 2, \ldots, K\}$. We therefore additionally monitor the practical
consequences of near-constancy under the deterministic assignment rule used for
evaluation:
\[
  \hat c_n
  :=
  \arg\max_{c}
  \mathbb{P}^{C\mid Z}\!\left(c\mid\mu_{\phi_1}(x_n)\right).
\]
To this end, we define the empirical component-occupancy distribution
\[
  \bar r_{\mathrm{hard}}
  :=
  \frac{1}{N}\sum_{n=1}^{N}
  \operatorname{OneHot}(\hat c_n).
\]
We report
\[
  H_{\mathrm{occ}}
  :=
  H(\bar r_{\mathrm{hard}}),
\]
where
\[
  H(p) := -\sum_{c=1}^{K} p(c)\log p(c)
\]
denotes the entropy, measured in nats, of a distribution $p$ on
$\{1,\dots,K\}$. In particular, $H(p) \in [0,\log K]$. If every $f_c(z)$ is constant, then, under a fixed deterministic tie-breaking rule, all samples are assigned to the same component and $H_{\mathrm{occ}}=0$. Near-constancy also tends to produce low $H_{\mathrm{occ}}$, except near ties, where small variations may change the maximizing component across samples. A small $H_{\mathrm{occ}}$ does not imply that the functions $f_c(z)$ are nearly constant, because $H_{\mathrm{occ}}$ depends only on the hard assignments and therefore discards the magnitudes of the component probabilities. In particular, the values of $f_c(z)$ may vary substantially across samples while the same component remains maximal, resulting in $H_{\mathrm{occ}}=0$ even though the $f_c(z)$ are far from constant. Low $H_{\mathrm{occ}}$ may also reflect genuinely imbalanced clusters. We therefore interpret $H_{\mathrm{occ}}$ as a diagnostic tool, rather than as a direct measure of the constancy of $f_c(z)$.

After matching the cluster identifiers $\hat c_n$ to the ground-truth classes using the Hungarian algorithm, we additionally report clustering accuracy (ACC) and macro $F_1$. The latter is defined as
\begin{equation*}
    \text{macro } F_1 := \frac{1}{K}\sum_{c=1}^K F_{1,c},
\end{equation*}
where
\begin{equation*}
    F_{1,c} := \frac{2\,\text{TP}_c}
    {2\,\text{TP}_c + \text{FP}_c + \text{FN}_c},
\end{equation*}
and $\text{TP}_c$, $\text{FP}_c$, and $\text{FN}_c$ denote, respectively, the
numbers of true positives, false positives, and false negatives for class $c$.
Clustering accuracy is defined as
\begin{equation*}
    \text{ACC} := \frac{\text{TP}}{N},
\end{equation*}
where $\text{TP}$ denotes the total number of correctly assigned samples after
matching.

\subsection{Results}\label{sec:results_q1}

\begin{figure}[p]
    \centering
    \includegraphics[width=0.9\textwidth]
        {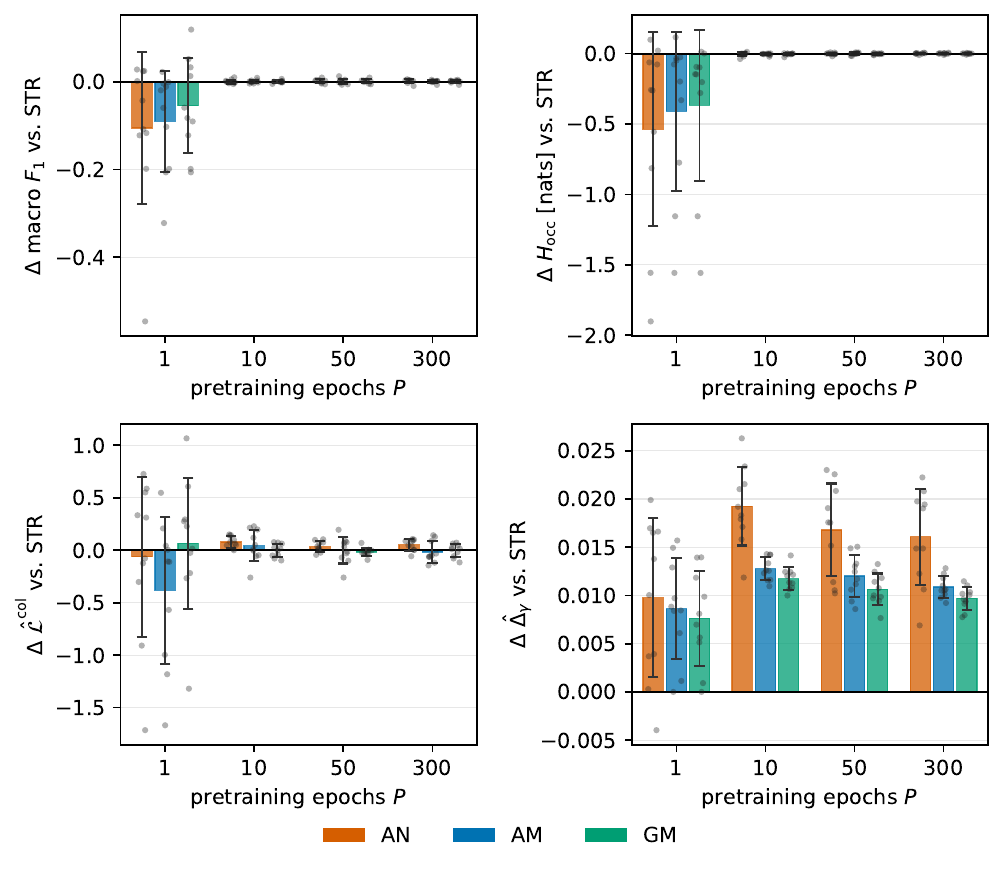}
    \caption{MNIST paired differences relative to \textsc{STR}. Bars show the
    mean over seed-matched pairs, whiskers show one standard deviation, and
    dots show individual pairs.}
    \label{fig:q1_mnist_paired}
\end{figure}

\begin{figure}[p]
    \centering
    \includegraphics[width=0.9\textwidth]
        {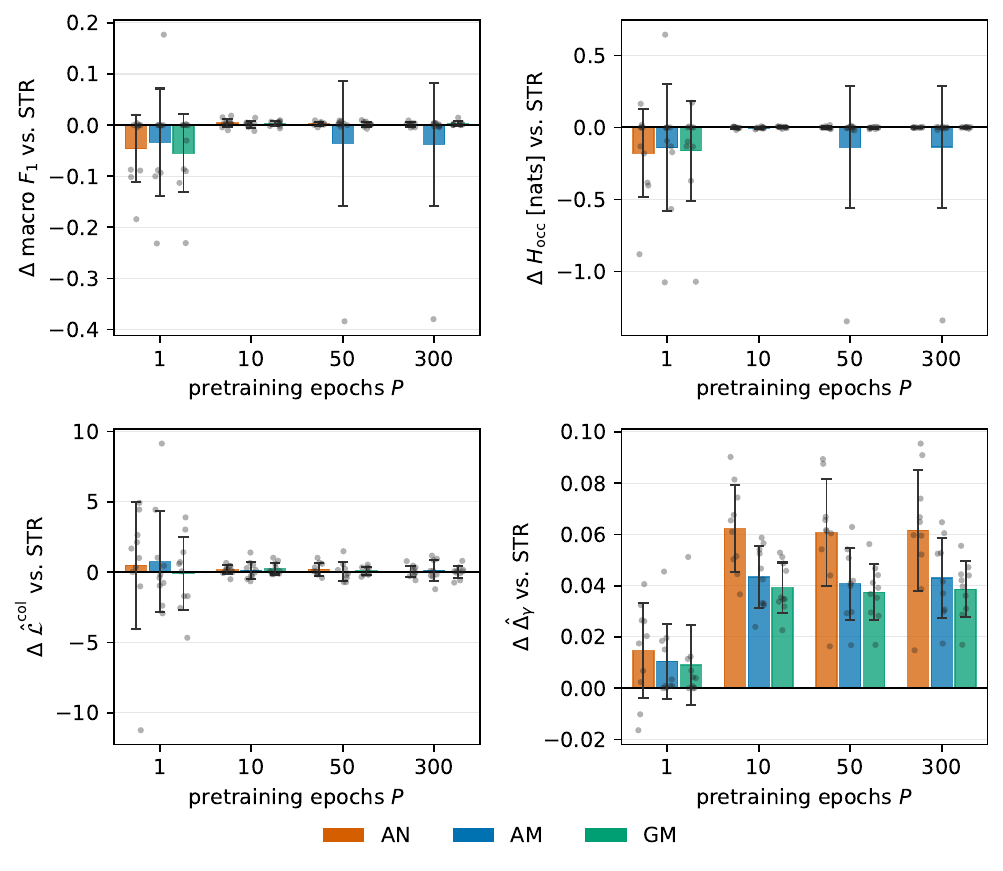}
    \caption{Reuters-10k paired differences relative to \textsc{STR}. Bars show the
    mean over seed-matched pairs, whiskers show one standard deviation, and
    dots show individual pairs.}
    \label{fig:q1_reuters_paired}
\end{figure}

\begin{figure}[p]
    \centering
    \includegraphics[width=0.9\textwidth]
        {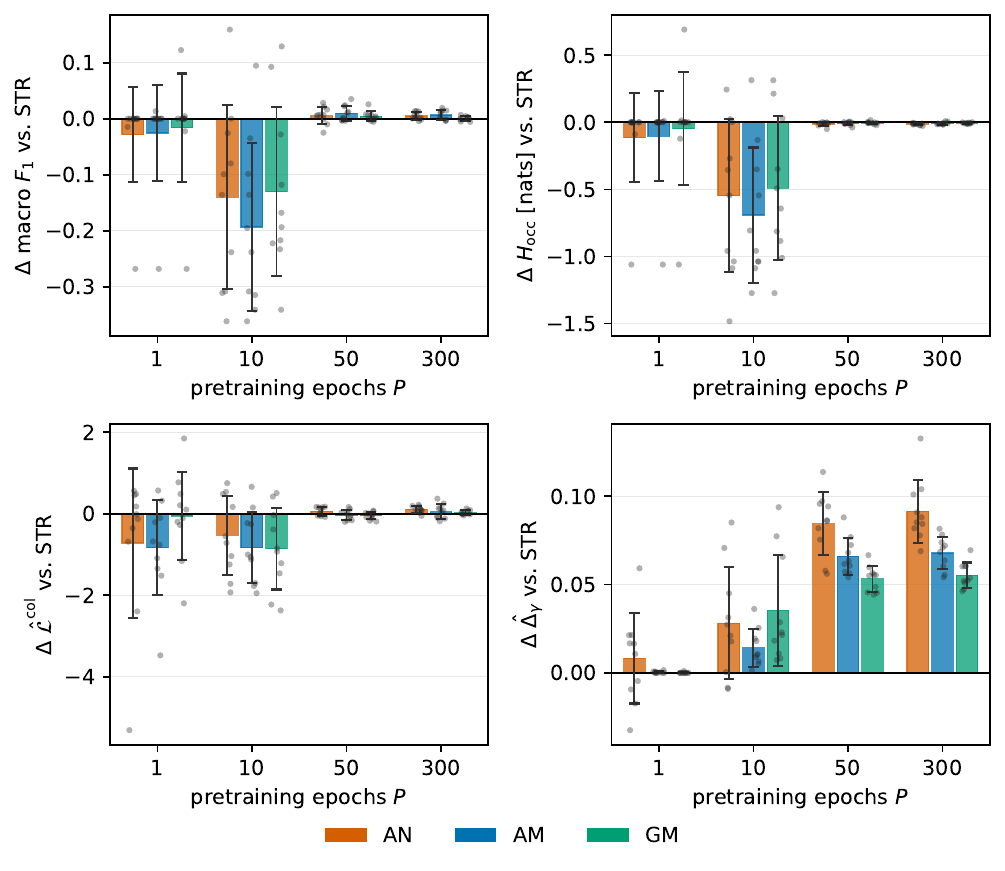}
    \caption{HHAR paired differences relative to \textsc{STR}. Bars show the
    mean over seed-matched pairs, whiskers show one standard deviation, and
    dots show individual pairs.}
    \label{fig:q1_hhar_paired}
\end{figure}

\begin{figure}[p]
    \centering
    \includegraphics[width=\textwidth]
        {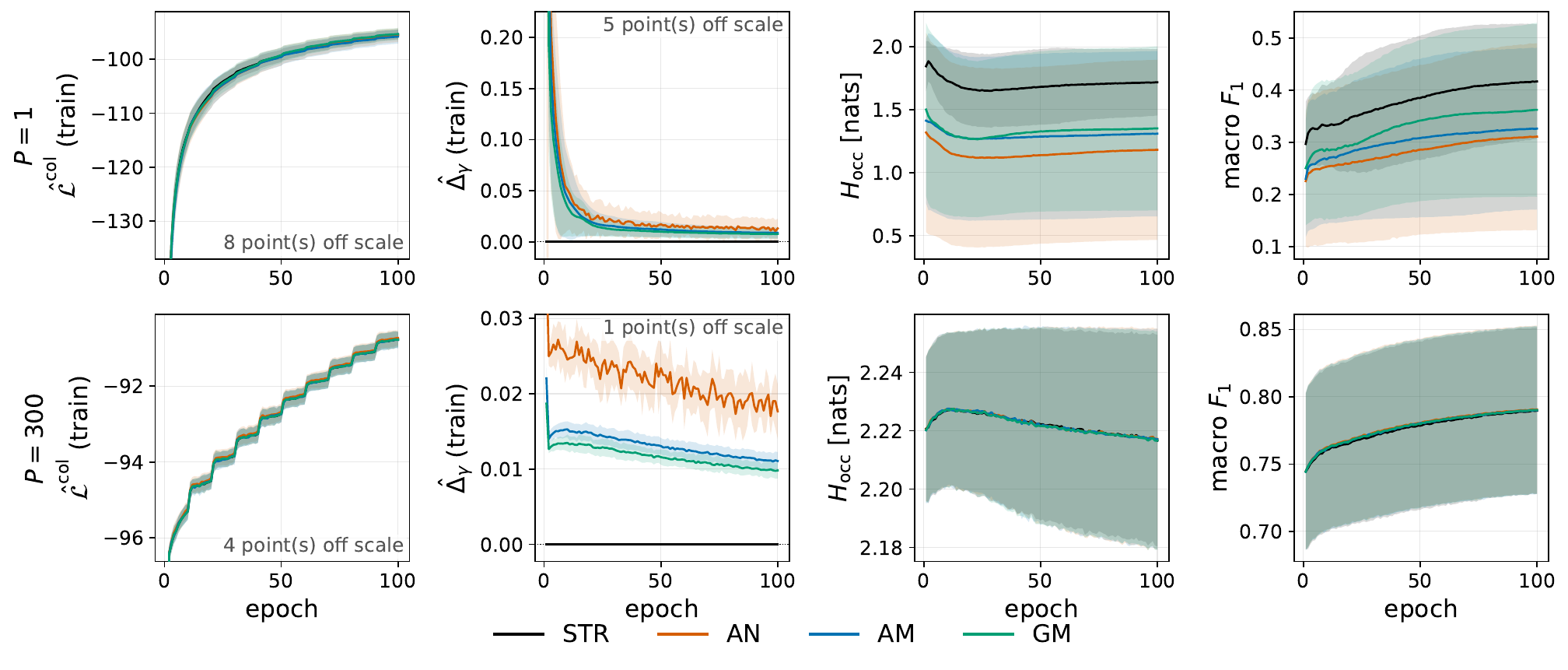}
    \caption{MNIST epoch-wise trajectories under low and high pretraining.
    Curves and bands show the mean and one standard deviation over seeds. For $\hat{\mathcal{L}}^{\mathrm{col}}$ and $\hat{\Delta}_{\gamma}$ the $y$-axis is scaled to the bulk of the trajectory, so that spikes are clipped out of the view (``$k$ point(s) off scale''). No data are excluded from any reported quantity.}
    \label{fig:q1_mnist_trajectories}
\end{figure}

\begin{figure}[p]
    \centering
    \includegraphics[width=\textwidth]
        {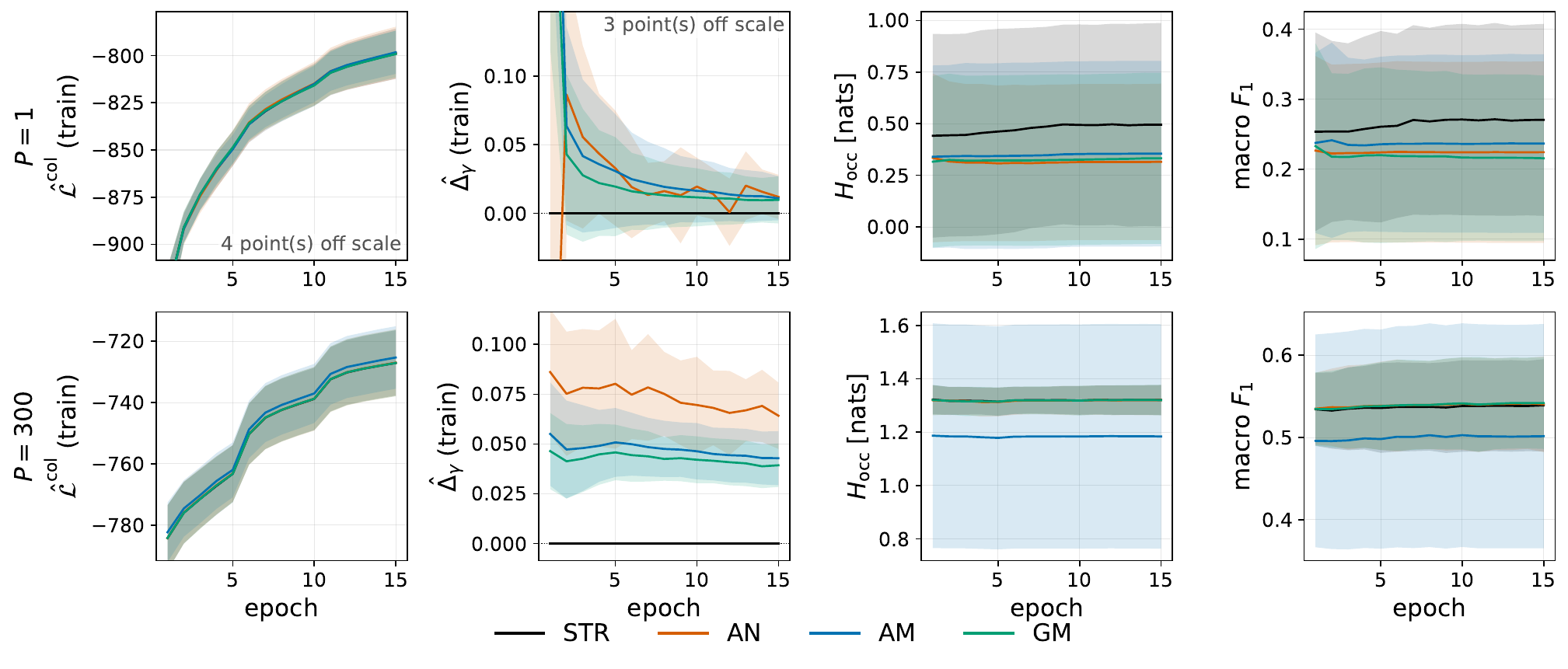}
    \caption{Reuters-10k epoch-wise trajectories under low and high pretraining.
    Curves and bands show the mean and one standard deviation over seeds. For $\hat{\mathcal{L}}^{\mathrm{col}}$ and $\hat{\Delta}_{\gamma}$ the $y$-axis is scaled to the bulk of the trajectory, so that spikes are clipped out of the view (``$k$ point(s) off scale''). No data are excluded from any reported quantity.}
    \label{fig:q1_reuters_trajectories}
\end{figure}

\begin{figure}[p]
    \centering
    \includegraphics[width=\textwidth]
        {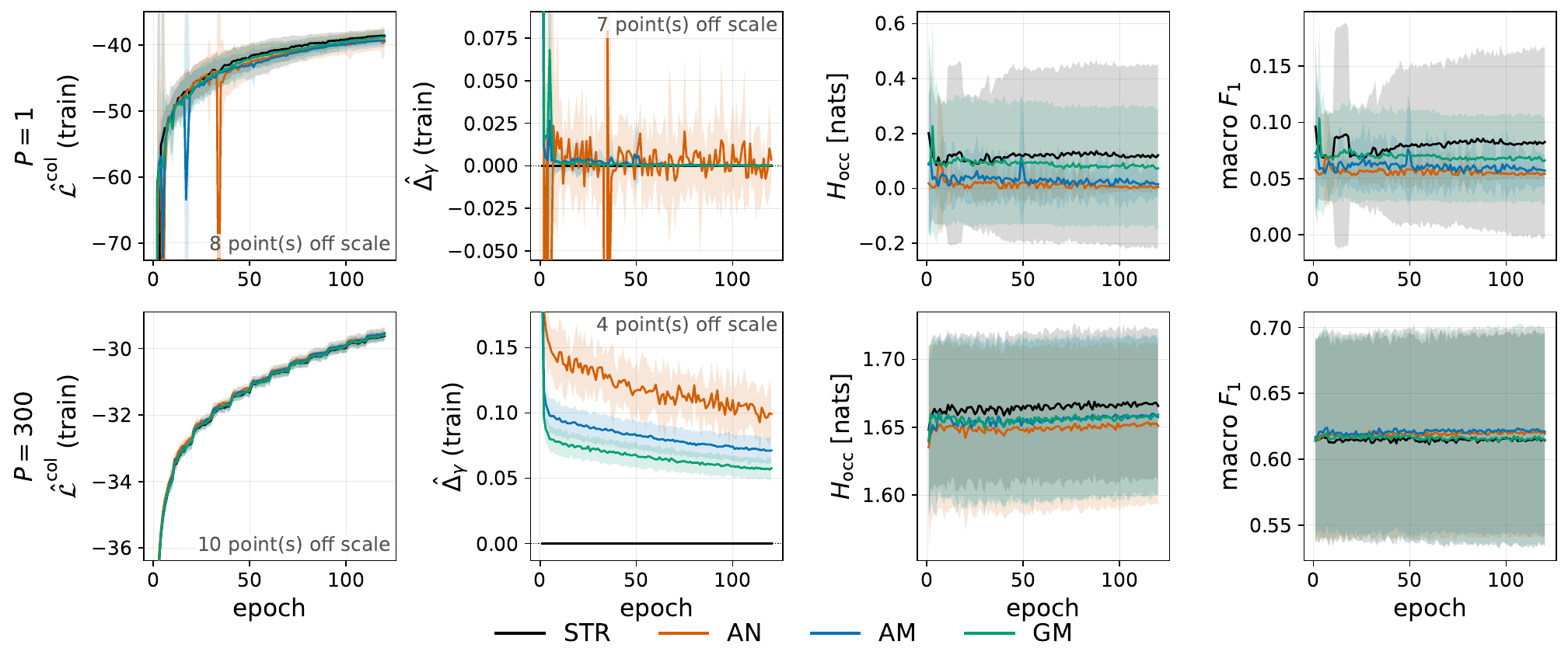}
    \caption{HHAR epoch-wise trajectories under low and high pretraining.
    Curves and bands show the mean and one standard deviation over seeds. For $\hat{\mathcal{L}}^{\mathrm{col}}$ and $\hat{\Delta}_{\gamma}$ the $y$-axis is scaled to the bulk of the trajectory, so that spikes are clipped out of the view (``$k$ point(s) off scale''). No data are excluded from any reported quantity.}
    \label{fig:q1_hhar_trajectories}
\end{figure}

Tables~\ref{tab:q1_mnist_abs}--\ref{tab:q1_hhar_abs} report the absolute final
results, whereas Figures~\ref{fig:q1_mnist_paired}--\ref{fig:q1_hhar_paired}
report the seed-matched differences relative to \textsc{STR}. A value below zero
for macro $F_1$, $H_{\mathrm{occ}}$, or $\hat{\mathcal L}^{\mathrm{col}}$
indicates that the respective variant attained a lower value than \textsc{STR}.
Since \textsc{STR} has a zero kernel gap by construction, the difference shown in the $\hat{\Delta}_{\gamma}$ panel equals the absolute (quasi-)gap of the respective variant.
Figures~\ref{fig:q1_mnist_trajectories}--\ref{fig:q1_hhar_trajectories} show
epoch-wise trajectories for $P=1$ and $P=300$.

To facilitate comparison with the best-run performance emphasized by
\citet{jiang_variational_2017}, we additionally report the observed minimum and
maximum ACC and macro $F_1$ values in Appendix~\ref{app_add_re}, Table \ref{tab:app_performance_ranges}. The relevant
variant here is \textsc{AN}, since it implements the estimator used by
\citet{jiang_variational_2017}. Across pretraining budgets, its maximum ACC
values are comparable to those reported there for MNIST ($0.9533$ vs.\
$0.9446$) and HHAR ($0.8189$ vs.\ $0.8446$), whereas the value for Reuters-10k
remains lower ($0.7018$ vs.\ $0.7983$).

\begin{table}[p]
\centering
\begingroup
\setlength{\tabcolsep}{3.5pt}
\renewcommand{\arraystretch}{1.08}
\caption{Final MNIST results. Entries are mean $\pm$ standard deviation over
ten seeds. Occupancy entropy is measured in nats.}
\begin{tabular}{@{}ccrrrrr@{}}
\toprule
$P$ & Kernel & ACC & Macro $F_1$ & $H_{\mathrm{occ}}$
& $\widehat{\mathcal L}^{\mathrm{col}}$ & $\hat{\Delta}_{\gamma}$ \\
\midrule
1
& \textsc{STR} & $0.497\pm0.115$ & $0.417\pm0.110$ & $1.718\pm0.265$ & $-95.22\pm0.92$ & $0$ \\
& \textsc{AN}  & $0.397\pm0.169$ & $0.311\pm0.179$ & $1.181\pm0.716$ & $-95.28\pm1.21$ & $0.0098\pm0.0082$ \\
& \textsc{AM}  & $0.412\pm0.150$ & $0.326\pm0.155$ & $1.309\pm0.657$ & $-95.60\pm1.31$ & $0.0086\pm0.0052$ \\
& \textsc{GM}  & $0.454\pm0.162$ & $0.362\pm0.167$ & $1.351\pm0.652$ & $-95.15\pm1.12$ & $0.0076\pm0.0049$ \\
\addlinespace
10
& \textsc{STR} & $0.752\pm0.037$ & $0.727\pm0.041$ & $2.203\pm0.042$ & $-91.79\pm0.17$ & $0$ \\
& \textsc{AN}  & $0.754\pm0.036$ & $0.727\pm0.040$ & $2.197\pm0.051$ & $-91.71\pm0.21$ & $0.0192\pm0.0041$ \\
& \textsc{AM}  & $0.753\pm0.038$ & $0.727\pm0.041$ & $2.198\pm0.048$ & $-91.75\pm0.28$ & $0.0128\pm0.0012$ \\
& \textsc{GM}  & $0.753\pm0.036$ & $0.727\pm0.040$ & $2.199\pm0.048$ & $-91.79\pm0.20$ & $0.0117\pm0.0012$ \\
\addlinespace
50
& \textsc{STR} & $0.794\pm0.027$ & $0.768\pm0.025$ & $2.204\pm0.023$ & $-91.07\pm0.18$ & $0$ \\
& \textsc{AN}  & $0.794\pm0.025$ & $0.770\pm0.024$ & $2.202\pm0.026$ & $-91.03\pm0.18$ & $0.0168\pm0.0048$ \\
& \textsc{AM}  & $0.794\pm0.026$ & $0.769\pm0.025$ & $2.203\pm0.026$ & $-91.07\pm0.26$ & $0.0120\pm0.0022$ \\
& \textsc{GM}  & $0.795\pm0.025$ & $0.770\pm0.024$ & $2.202\pm0.025$ & $-91.09\pm0.19$ & $0.0106\pm0.0016$ \\
\addlinespace
300
& \textsc{STR} & $0.811\pm0.055$ & $0.790\pm0.062$ & $2.217\pm0.036$ & $-90.55\pm0.21$ & $0$ \\
& \textsc{AN}  & $0.811\pm0.056$ & $0.791\pm0.062$ & $2.217\pm0.038$ & $-90.50\pm0.21$ & $0.0161\pm0.0050$ \\
& \textsc{AM}  & $0.811\pm0.056$ & $0.790\pm0.062$ & $2.217\pm0.038$ & $-90.57\pm0.28$ & $0.0109\pm0.0011$ \\
& \textsc{GM}  & $0.811\pm0.056$ & $0.790\pm0.062$ & $2.217\pm0.037$ & $-90.56\pm0.22$ & $0.0097\pm0.0012$ \\
\bottomrule
\end{tabular}
\label{tab:q1_mnist_abs}
\endgroup
\end{table}

\begin{table}[p]
\centering
\begingroup
\setlength{\tabcolsep}{3.5pt}
\renewcommand{\arraystretch}{1.08}
\caption{Final Reuters-10k results. Entries are mean $\pm$ standard deviation
over ten seeds. Occupancy entropy is measured in nats.}
\begin{tabular}{@{}ccrrrrr@{}}
\toprule
$P$ & Kernel & ACC & Macro $F_1$ & $H_{\mathrm{occ}}$
& $\widehat{\mathcal L}^{\mathrm{col}}$ & $\hat{\Delta}_{\gamma}$ \\
\midrule
1
& \textsc{STR} & $0.464\pm0.074$ & $0.271\pm0.137$ & $0.495\pm0.493$ & $-795.71\pm13.78$ & $0$ \\
& \textsc{AN}  & $0.458\pm0.091$ & $0.224\pm0.130$ & $0.315\pm0.379$ & $-795.21\pm14.27$ & $0.0146\pm0.0186$ \\
& \textsc{AM}  & $0.459\pm0.065$ & $0.237\pm0.128$ & $0.355\pm0.450$ & $-794.96\pm11.97$ & $0.0105\pm0.0147$ \\
& \textsc{GM}  & $0.431\pm0.071$ & $0.216\pm0.118$ & $0.333\pm0.414$ & $-795.80\pm12.97$ & $0.0091\pm0.0155$ \\
\addlinespace
10
& \textsc{STR} & $0.598\pm0.044$ & $0.539\pm0.060$ & $1.337\pm0.044$ & $-735.06\pm13.61$ & $0$ \\
& \textsc{AN}  & $0.602\pm0.042$ & $0.543\pm0.058$ & $1.335\pm0.043$ & $-734.90\pm13.62$ & $0.0623\pm0.0169$ \\
& \textsc{AM}  & $0.600\pm0.043$ & $0.541\pm0.059$ & $1.333\pm0.044$ & $-734.94\pm13.78$ & $0.0434\pm0.0121$ \\
& \textsc{GM}  & $0.601\pm0.043$ & $0.542\pm0.059$ & $1.338\pm0.042$ & $-734.81\pm13.41$ & $0.0392\pm0.0099$ \\
\addlinespace
50
& \textsc{STR} & $0.621\pm0.050$ & $0.552\pm0.051$ & $1.319\pm0.045$ & $-723.17\pm11.01$ & $0$ \\
& \textsc{AN}  & $0.623\pm0.049$ & $0.555\pm0.051$ & $1.318\pm0.043$ & $-722.98\pm11.07$ & $0.0608\pm0.0208$ \\
& \textsc{AM}  & $0.609\pm0.079$ & $0.516\pm0.139$ & $1.182\pm0.418$ & $-721.46\pm10.46$ & $0.0407\pm0.0142$ \\
& \textsc{GM}  & $0.623\pm0.051$ & $0.554\pm0.054$ & $1.316\pm0.047$ & $-723.09\pm10.92$ & $0.0374\pm0.0109$ \\
\addlinespace
300
& \textsc{STR} & $0.607\pm0.066$ & $0.539\pm0.056$ & $1.320\pm0.056$ & $-723.19\pm10.83$ & $0$ \\
& \textsc{AN}  & $0.610\pm0.066$ & $0.540\pm0.058$ & $1.320\pm0.057$ & $-723.13\pm11.11$ & $0.0617\pm0.0236$ \\
& \textsc{AM}  & $0.595\pm0.087$ & $0.502\pm0.136$ & $1.184\pm0.420$ & $-721.44\pm10.44$ & $0.0430\pm0.0157$ \\
& \textsc{GM}  & $0.610\pm0.065$ & $0.542\pm0.056$ & $1.320\pm0.057$ & $-723.18\pm11.06$ & $0.0386\pm0.0109$ \\
\bottomrule
\end{tabular}
\label{tab:q1_reuters_abs}
\endgroup
\end{table}

\begin{table}[p]
\centering
\begingroup
\setlength{\tabcolsep}{3.5pt}
\renewcommand{\arraystretch}{1.08}
\caption{Final HHAR results. Entries are mean $\pm$ standard deviation over
ten seeds. Occupancy entropy is measured in nats.}
\label{tab:q1_hhar_abs}
\begin{tabular}{@{}ccrrrrr@{}}
\toprule
$P$ & Kernel & ACC & Macro $F_1$ & $H_{\mathrm{occ}}$
& $\widehat{\mathcal L}^{\mathrm{col}}$ & $\hat{\Delta}_{\gamma}$ \\
\midrule
1
& \textsc{STR} & $0.220\pm0.094$ & $0.083\pm0.084$ & $0.121\pm0.333$ & $-38.63\pm1.09$ & $0$ \\
& \textsc{AN}  & $0.189\pm0.002$ & $0.054\pm0.004$ & $0.005\pm0.017$ & $-39.35\pm1.81$ & $0.0082\pm0.0256$ \\
& \textsc{AM}  & $0.191\pm0.008$ & $0.057\pm0.013$ & $0.015\pm0.048$ & $-39.46\pm1.32$ & $0.0004\pm0.0005$ \\
& \textsc{GM}  & $0.206\pm0.053$ & $0.066\pm0.039$ & $0.073\pm0.217$ & $-38.68\pm1.11$ & $0.0001\pm0.0003$ \\
\addlinespace
10
& \textsc{STR} & $0.445\pm0.086$ & $0.316\pm0.111$ & $1.067\pm0.338$ & $-33.28\pm0.77$ & $0$ \\
& \textsc{AN}  & $0.321\pm0.122$ & $0.176\pm0.127$ & $0.520\pm0.470$ & $-33.81\pm0.87$ & $0.0282\pm0.0316$ \\
& \textsc{AM}  & $0.275\pm0.092$ & $0.123\pm0.079$ & $0.375\pm0.406$ & $-34.11\pm1.02$ & $0.0142\pm0.0106$ \\
& \textsc{GM}  & $0.324\pm0.120$ & $0.186\pm0.115$ & $0.576\pm0.448$ & $-34.13\pm0.97$ & $0.0355\pm0.0315$ \\
\addlinespace
50
& \textsc{STR} & $0.619\pm0.079$ & $0.587\pm0.086$ & $1.670\pm0.048$ & $-29.87\pm0.16$ & $0$ \\
& \textsc{AN}  & $0.629\pm0.083$ & $0.593\pm0.092$ & $1.657\pm0.049$ & $-29.81\pm0.23$ & $0.0845\pm0.0178$ \\
& \textsc{AM}  & $0.633\pm0.081$ & $0.597\pm0.090$ & $1.661\pm0.050$ & $-29.90\pm0.25$ & $0.0659\pm0.0106$ \\
& \textsc{GM}  & $0.624\pm0.081$ & $0.591\pm0.087$ & $1.665\pm0.050$ & $-29.92\pm0.19$ & $0.0533\pm0.0072$ \\
\addlinespace
300
& \textsc{STR} & $0.646\pm0.070$ & $0.614\pm0.081$ & $1.666\pm0.056$ & $-29.51\pm0.15$ & $0$ \\
& \textsc{AN}  & $0.654\pm0.066$ & $0.619\pm0.079$ & $1.651\pm0.058$ & $-29.40\pm0.19$ & $0.0915\pm0.0178$ \\
& \textsc{AM}  & $0.655\pm0.066$ & $0.621\pm0.079$ & $1.658\pm0.058$ & $-29.45\pm0.23$ & $0.0679\pm0.0093$ \\
& \textsc{GM}  & $0.648\pm0.070$ & $0.615\pm0.081$ & $1.659\pm0.058$ & $-29.48\pm0.16$ & $0.0554\pm0.0072$ \\
\bottomrule
\end{tabular}
\endgroup
\end{table}

\paragraph{Limited pretraining.}
Under the smallest pretraining budgets, every variant that carries an
additional gap term tends to attain lower macro $F_1$ and lower
$H_{\mathrm{occ}}$ than its matched \textsc{STR} run. On MNIST at $P=1$,
macro $F_1$ drops from $0.417$ (\textsc{STR}) to $0.311$--$0.362$, with
negative paired differences for most seeds. On HHAR, the clearest separation
occurs at $P=10$, where macro $F_1$ drops from $0.316$ to $0.123$--$0.186$,
and the paired differences are negative for nine of the ten seeds for
\textsc{AN}, \textsc{AM}, and eight of the ten seeds for \textsc{GM}.
Reuters-10k shows the same
direction at $P=1$, though with large seed dispersion. Additionally, we
observe $\hat \Delta_{\gamma}$ values that are relatively close to zero.

The paired differences for $\widehat{\mathcal L}^{\mathrm{col}}$ are
comparatively small and not uniformly negative, so the weaker clustering is not merely a consequence of a worse value of the kernel-independent part of the objective.

Table~\ref{tab:app_performance_ranges} in Appendix~\ref{app_add_re} provides further evidence consistent with complete cluster collapse. Assigning all samples to a single cluster yields an ACC of $0.1125$ and a macro $F_1$ score of $0.0202$ on MNIST. The corresponding values are $0.4312$ and $0.1506$ on Reuters-10k, and $0.1888$ and $0.0529$ on HHAR. On MNIST with $P=1$ and HHAR with $P=10$, the minimum ACC and macro $F_1$ scores over the ten seeds match these single-cluster values for \textsc{AN}, \textsc{AM}, and \textsc{GM}, whereas the minima for \textsc{STR} remain higher.

\paragraph{Sufficient pretraining.}
From $P=10$ onward on MNIST and Reuters-10k, apart from isolated collapsed runs of \textsc{AM} on Reuters-10k, and from $P=50$ onward on HHAR, the variants attain similar ACC, macro $F_1$, and $H_{\mathrm{occ}}$, and the paired clustering differences are centered close to zero. The budget at which this occurs is dataset-dependent.

Additionally, we observe that, with sufficient pretraining, the
$\hat \Delta_{\gamma}$ values are higher than those obtained with limited
pretraining. This may reflect that nearly constant
$f_c(z)$ allow for smaller $\hat \Delta_{\gamma}$ values for \textsc{AN},
\textsc{AM}, and \textsc{GM}.

\paragraph{Epoch-wise trajectories.}
The epoch-wise trajectories further show that, for both the low ($P=1$) and high ($P=300$) pretraining budgets, $\widehat{\mathcal L}^{\mathrm{col}}$ increases and $\hat \Delta_{\gamma}$ decreases on average over the course of training, indicating that the model learns with all kernels and at all pretraining budgets.

We also observe that the quasi-kernel gap of \textsc{AN} frequently becomes negative for $P=1$, most notably on HHAR. This is consistent with our analysis in Proposition~\ref{prop:sandwich}, since $\Delta_{MC}(\epsilon)$ is non-negative only in expectation.

\paragraph{Summary.}
The observations are consistent with the conjecture in Section~\ref{sec:mean-field_gap} and suggest that $\hat \Delta_{\gamma}$ matters mainly when the latent representation is poorly initialized. Once pretraining is sufficient, the choice among the kernels considered here has little practical
effect.

\FloatBarrier

\section{Conclusion}
We compared the variational objectives that are already in use in VAEs with
Gaussian mixture priors, rather than proposing a new model. For the factorization
family \eqref{eq:family_intro}, the ELBO splits into a
kernel-independent collapsed ELBO $\mathcal L^{\mathrm{col}}$ and a non-negative kernel gap $\Delta_{\gamma_x^{C|Z}}$ (Proposition~\ref{general:ELBO_decomposition}). The structural factorization \eqref{eq:str_fact} attains a zero gap by construction, whereas, for mean-field factorizations \eqref{eq:mean_f_assu}, a small
gap forces $f_c(z) = \mathbb{P}^{C\mid Z}(c|z)$ to be nearly constant where $q^{Z\mid X=x}$ places mass (Proposition~\ref{prop:small_zind_kernel_gap}).

Classifying the single-sample ELBO estimators derived in the papers we survey shows that
some papers assume a mean-field factorization but, in fact, optimize an unbiased estimator of $\mathcal L^{\mathrm{col}}$ (Pattern (ii)). This observation was already made by \citet{falck_multi-facet_2021}. We additionally conclude that, for Pattern~(ii), neither the mean-field assumption nor the subsequent analytical minimization of the ELBO with respect to $q^{C \mid X}$ (Proposition~\ref{prop:best_zind_gamma}) is necessary.
Furthermore, one widely used estimator $\hat{\mathcal{L}}_{\mathrm{an}}$ is biased with respect to both objectives for which it is derived (Pattern (iii)). Nevertheless, its expectation remains a
valid lower bound on the log-likelihood (Proposition~\ref{prop:sandwich}). Moreover, as with the mean-field kernels, a small quasi-kernel gap $\mathbb{E}_{p^{E}}\left[\Delta_{MC}(E)\right]$ forces $f_c(z)$ to be nearly constant where $q^{Z\mid X=x}$ places mass (Corollary~\ref{cor:small_delta_pattern_3}).

Based on Proposition~\ref{prop:small_zind_kernel_gap} and Corollary~\ref{cor:small_delta_pattern_3}, we made a conjecture (Section \ref{sec:mean-field_gap}) regarding the optimization behavior of ELBOs under \eqref{eq:mean_f_assu} (\textsc{AM}, \textsc{GM}) and $\hat{\mathcal{L}}_{\mathrm{an}}$ (\textsc{AN}). Empirically, on MNIST, Reuters-10k, and HHAR, using fixed hyperparameters across ten seeds, we found evidence consistent with that conjecture: with little pretraining, the variants carrying an additional (quasi-)gap term, \textsc{AN}, \textsc{AM}, and \textsc{GM}, attain lower macro $F_1$ and lower occupancy entropy $H_{\mathrm{occ}}$ than the ELBO under \eqref{eq:str_fact} (\textsc{STR}), while, with sufficient pretraining, these differences diminish, apart from isolated collapsed runs of \textsc{AM} on Reuters-10k.

Extending the analysis to richer latent graphs and other factorization
families remains future work.

Finally, Corollary~\ref{cor:ELBO} has a consequence for incorporating side information such as partial labels or pairwise constraints: for a fixed generative model, any kernel other than $\mathbb{P}^{C|Z}$ only loosens the bound. Such information should therefore enter through the generative model, as in \citet{manduchi_deep_2021}, rather than through the kernel.

\bibliography{Literature_TH}

@inproceedings{kingma_auto-encoding_2014,
	title = {Auto-{Encoding} {Variational} {Bayes}},
	url = {http://arxiv.org/abs/1312.6114},
	doi = {10.48550/arXiv.1312.6114},
	urldate = {2025-10-23},
	booktitle = {International {Conference} on {Learning} {Representations} ({ICLR})},
	author = {Kingma, Diederik P. and Welling, Max},
	year = {2014},
	note = {arXiv:1312.6114 [stat]},
}

@inproceedings{manduchi_deep_2022,
	title = {A {Deep} {Variational} {Approach} to {Clustering} {Survival} {Data}},
	url = {http://arxiv.org/abs/2106.05763},
	doi = {10.48550/arXiv.2106.05763},
	urldate = {2026-03-05},
	booktitle = {International {Conference} on {Learning} {Representations} ({ICLR})},
	author = {Manduchi, Laura and Marcinkevičs, Ričards and Massi, Michela C. and Weikert, Thomas and Sauter, Alexander and Gotta, Verena and Müller, Timothy and Vasella, Flavio and Neidert, Marian C. and Pfister, Marc and Stieltjes, Bram and Vogt, Julia E.},
	month = mar,
	year = {2022},
	note = {arXiv:2106.05763 [cs]},
}

@inproceedings{jiang_variational_2017,
	address = {Melbourne, Australia},
	title = {Variational {Deep} {Embedding}: {An} {Unsupervised} and {Generative} {Approach} to {Clustering}},
	isbn = {978-0-9992411-0-3},
	shorttitle = {Variational {Deep} {Embedding}},
	url = {https://www.ijcai.org/proceedings/2017/273},
	doi = {10.24963/ijcai.2017/273},
	language = {en},
	urldate = {2026-07-13},
	booktitle = {Proceedings of the {Twenty}-{Sixth} {International} {Joint} {Conference} on {Artificial} {Intelligence}},
	publisher = {International Joint Conferences on Artificial Intelligence Organization},
	author = {Jiang, Zhuxi and Zheng, Yin and Tan, Huachun and Tang, Bangsheng and Zhou, Hanning},
	month = aug,
	year = {2017},
	pages = {1965--1972},
}

@inproceedings{manduchi_deep_2021,
	title = {Deep {Conditional} {Gaussian} {Mixture} {Model} for {Constrained} {Clustering}},
	volume = {34},
	url = {https://proceedings.neurips.cc/paper/2021/hash/5dd9db5e033da9c6fb5ba83c7a7ebea9-Abstract.html},
	urldate = {2026-08-28},
	booktitle = {Advances in {Neural} {Information} {Processing} {Systems}},
	publisher = {Curran Associates, Inc.},
	author = {Manduchi, Laura and Chin-Cheong, Kieran and Michel, Holger and Wellmann, Sven and Vogt, Julia},
	year = {2021},
	pages = {11303--11314},
}

@misc{dilokthanakul_deep_2017,
	title = {Deep {Unsupervised} {Clustering} with {Gaussian} {Mixture} {Variational} {Autoencoders}},
	url = {http://arxiv.org/abs/1611.02648},
	doi = {10.48550/arXiv.1611.02648},
	urldate = {2026-09-07},
	publisher = {arXiv},
	author = {Dilokthanakul, Nat and Mediano, Pedro A. M. and Garnelo, Marta and Lee, Matthew C. H. and Salimbeni, Hugh and Arulkumaran, Kai and Shanahan, Murray},
	month = jan,
	year = {2017},
	note = {arXiv:1611.02648 [cs.LG]},
}

@inproceedings{na_deep_2020,
	address = {New York, NY, USA},
	series = {{CIKM} '20},
	title = {Deep {Generative} {Positive}-{Unlabeled} {Learning} under {Selection} {Bias}},
	isbn = {978-1-4503-6859-9},
	url = {https://dl.acm.org/doi/10.1145/3340531.3411971},
	doi = {10.1145/3340531.3411971},
	urldate = {2026-09-07},
	booktitle = {Proceedings of the 29th {ACM} {International} {Conference} on {Information} \& {Knowledge} {Management}},
	publisher = {Association for Computing Machinery},
	author = {Na, Byeonghu and Kim, Hyemi and Song, Kyungwoo and Joo, Weonyoung and Kim, Yoon-Yeong and Moon, Il-Chul},
	month = oct,
	year = {2020},
	pages = {1155--1164},
}

@inproceedings{falck_multi-facet_2021,
	title = {Multi-{Facet} {Clustering} {Variational} {Autoencoders}},
	volume = {34},
	url = {https://proceedings.neurips.cc/paper/2021/hash/48cb136b65a69e8c2aa22913a0d91b2f-Abstract.html},
	urldate = {2026-09-08},
	booktitle = {Advances in {Neural} {Information} {Processing} {Systems}},
	publisher = {Curran Associates, Inc.},
	author = {Falck, Fabian and Zhang, Haoting and Willetts, Matthew and Nicholson, George and Yau, Christopher and Holmes, Chris C},
	year = {2021},
	pages = {8676--8690},
}

@article{xu_deep_2024,
	title = {Deep {Variational} {Incomplete} {Multi}-{View} {Clustering}: {Exploring} {Shared} {Clustering} {Structures}},
	volume = {38},
	copyright = {Copyright (c) 2024 Association for the Advancement of Artificial Intelligence},
	issn = {2374-3468},
	shorttitle = {Deep {Variational} {Incomplete} {Multi}-{View} {Clustering}},
	url = {https://ojs.aaai.org/index.php/AAAI/article/view/29548},
	doi = {10.1609/aaai.v38i14.29548},
	language = {en},
	number = {14},
	urldate = {2026-09-08},
	journal = {Proceedings of the AAAI Conference on Artificial Intelligence},
	author = {Xu, Gehui and Wen, Jie and Liu, Chengliang and Hu, Bing and Liu, Yicheng and Fei, Lunke and Wang, Wei},
	month = mar,
	year = {2024},
	pages = {16147--16155},
}

@article{you_tc-vade_2025,
	title = {{TC}-{VaDE}: {Variational} deep temporal clustering in online multiplayer games},
	shorttitle = {{TC}-{VaDE}},
	url = {https://aaltodoc.aalto.fi/handle/123456789/138305},
	language = {en},
	urldate = {2026-09-08},
	author = {You, Jieming},
	month = jul,
	year = {2025},
}

@misc{courrier_unsupervised_2026,
	title = {From {Unsupervised} to {Guided} {Clustering}: {A} {Variational} {Implementation}},
	shorttitle = {From {Unsupervised} to {Guided} {Clustering}},
	url = {http://arxiv.org/abs/2604.05513},
	doi = {10.48550/arXiv.2604.05513},
	urldate = {2026-09-08},
	publisher = {arXiv},
	author = {Courrier, Violaine and Biernacki, Christophe},
	month = apr,
	year = {2026},
	note = {arXiv:2604.05513 [stat.ME]},
}

@misc{hsieh_cavachon_2024,
	title = {{CAVACHON}: a hierarchical variational autoencoder to integrate multi-modal single-cell data},
	shorttitle = {{CAVACHON}},
	url = {http://arxiv.org/abs/2405.18655},
	doi = {10.48550/arXiv.2405.18655},
	urldate = {2026-09-08},
	publisher = {arXiv},
	author = {Hsieh, Ping-Han and Hsiao, Ru-Xiu and Ferenc, Katalin and Mathelier, Anthony and Burkholz, Rebekka and Chen, Chien-Yu and Sandve, Geir Kjetil and Belova, Tatiana and Kuijjer, Marieke Lydia},
	month = may,
	year = {2024},
	note = {arXiv:2405.18655 [cs.LG]},
}

@inproceedings{li_unsupervised_2020,
	title = {Unsupervised {Clustering} through {Gaussian} {Mixture} {Variational} {AutoEncoder} with {Non}-{Reparameterized} {Variational} {Inference} and {Std} {Annealing}},
	issn = {2161-4407},
	url = {https://ieeexplore.ieee.org/document/9207493},
	doi = {10.1109/IJCNN48605.2020.9207493},
	urldate = {2026-09-11},
	booktitle = {2020 {International} {Joint} {Conference} on {Neural} {Networks} ({IJCNN})},
	author = {Li, Zhihan and Zhao, Youjian and Xu, Haowen and Chen, Wenxiao and Xu, Shangqing and Li, Yilin and Pei, Dan},
	month = jul,
	year = {2020},
	note = {ISSN: 2161-4407},
	pages = {1--8},
}

@article{ma_achieving_2022,
	title = {Achieving deep clustering through the use of variational autoencoders and similarity-based loss},
	volume = {19},
	issn = {1551-0018},
	url = {http://www.aimspress.com/article/doi/10.3934/mbe.2022484},
	doi = {10.3934/mbe.2022484},
	language = {en},
	number = {10},
	urldate = {2026-09-11},
	journal = {Mathematical Biosciences and Engineering},
	author = {Ma, He},
	year = {2022},
	pages = {10344--10360},
}

@inproceedings{xu_beyond_2026,
	title = {Beyond {Independence}: {Learning} {Correlated} {Views} for {Variational} {Incomplete} {Multi}-{View} {Clustering}},
	shorttitle = {Beyond {Independence}},
	url = {https://openreview.net/forum?id=i64wamCd0h},
	language = {en},
	urldate = {2026-09-12},
	booktitle = {Forty-third {International} {Conference} on {Machine} {Learning}},
	author = {Xu, Zheming and Tang, Aiyue and Chen, Shidi and Zou, Xuechao and Lang, Congyan and Mancisidor, Rogelio A. and Kampffmeyer, Michael},
	month = jun,
	year = {2026},
}

@inproceedings{jang_categorical_2017,
	title = {Categorical {Reparameterization} with {Gumbel}-{Softmax}},
	url = {https://openreview.net/forum?id=rkE3y85ee},
	language = {en},
	urldate = {2026-09-12},
	booktitle = {International {Conference} on {Learning} {Representations} ({ICLR})},
	author = {Jang, Eric and Gu, Shixiang and Poole, Ben},
	month = feb,
	year = {2017},
}

@inproceedings{loaiza-ganem_continuous_2019,
	title = {The continuous {Bernoulli}: fixing a pervasive error in variational autoencoders},
	volume = {32},
	shorttitle = {The continuous {Bernoulli}},
	url = {https://proceedings.neurips.cc/paper/2019/hash/f82798ec8909d23e55679ee26bb26437-Abstract.html},
	urldate = {2026-10-10},
	booktitle = {Advances in {Neural} {Information} {Processing} {Systems}},
	publisher = {Curran Associates, Inc.},
	author = {Loaiza-Ganem, Gabriel and Cunningham, John},
	year = {2019},
}

@inproceedings{teh_collapsed_2006,
	title = {A {Collapsed} {Variational} {Bayesian} {Inference} {Algorithm} for {Latent} {Dirichlet} {Allocation}},
	volume = {19},
	url = {https://proceedings.neurips.cc/paper/2006/hash/532b7cbe070a3579f424988a040752f2-Abstract.html},
	urldate = {2026-10-28},
	booktitle = {Advances in {Neural} {Information} {Processing} {Systems}},
	publisher = {MIT Press},
	author = {Teh, Yee and Newman, David and Welling, Max},
	year = {2006},
}

@book{kurihara_collapsed_2007,
	series = {Proceedings of the 20th {International} {Joint} {Conference} on {Artificial} {Intelligence} ({IJCAI})},
	title = {Collapsed {Variational} {Dirichlet} {Process} {Mixture} {Models}},
	language = {en},
	author = {Kurihara, Kenichi and Welling, Max and Teh, Yee},
	year = {2007},
}

@book{tsybakov_introduction_2009,
	address = {New York, NY},
	series = {Springer {Series} in {Statistics}},
	title = {Introduction to {Nonparametric} {Estimation}},
	copyright = {https://www.springernature.com/gp/researchers/text-and-data-mining},
	isbn = {978-0-387-79051-0 978-0-387-79052-7},
	url = {https://link.springer.com/10.1007/b13794},
	doi = {10.1007/b13794},
	language = {en},
	urldate = {2026-11-09},
	publisher = {Springer},
	author = {Tsybakov, Alexandre B.},
	year = {2009},
}
\bibliographystyle{tmlr}

\appendix

\section{The Monte Carlo Approximation of the Collapsed ELBO}\label{app:mc_new_elbo}
Corollary~\ref{cor:ELBO} shows that $\mathcal{L}^{\mathrm{col}}$ is precisely the ELBO under factorization \eqref{eq:str_fact}. Substituting $\gamma_x^{C|Z}=\mathbb{P}^{C\mid Z}$ into \eqref{eq:ELBO_terms}, we can therefore express $\mathcal{L}^{\mathrm{col}}$ as
\begin{equation}\label{eq:ELBO_terms_l_col}
    \begin{split}
    &\mathcal{L}^{\mathrm{col}}
      =\mathbb{E}_{q^{Z|X=x}}\big[\log\mathbb{P}^{X|Z}(x|Z)\big]
       + \mathbb{E}_{q^{Z|X=x}\mathbb{P}^{C|Z}}\left[\log \mathbb{P}^{Z|C}\right]\\
      &+ \mathbb{E}_{q^{Z|X=x}\mathbb{P}^{C|Z}}\left[\log\mathbb{P}^{C}\right]
      - \mathbb{E}_{q^{Z|X=x}}\left[\log q^{Z|X=x}\right]
      - \mathbb{E}_{q^{Z|X=x}\mathbb{P}^{C|Z}}\left[\log\mathbb{P}^{C|Z}\right].
    \end{split}
\end{equation}

Here, we derive a single-sample Monte Carlo approximation of $\mathcal{L}^{\mathrm{col}}$ that can be used for variational inference. To this end, we draw samples $z \sim q^{Z \mid X=x}$ and $\epsilon \sim p^E$. We consider each term in \eqref{eq:ELBO_terms_l_col} separately. The first expectation is approximated by
\begin{equation}\label{eq:recon}
    \begin{split}
        &\mathbb{E}_{q^{Z|X=x}}\big[\log\mathbb{P}^{X|Z}(x|Z)\big] \quad (\text{Repara. Trick})\\
        &= \mathbb{E}_{p^{E}}\left[\log\mathbb{P}^{X|Z}(x|g_{\phi, x}(E))\right]  \quad (\text{MC Estim.})\\
        &\approx  \log\mathbb{P}^{X|Z}(x|g_{\phi, x}(\epsilon)),
    \end{split}
\end{equation}
which, by Assumption~\ref{assu_x_under_z}, evaluates to
\begin{equation}\label{eq:real_recon}
    -\frac{D}{2}\log\!\frac{2\pi}{\alpha}
    -\frac{\alpha}{2}\big\lVert x-\mu_m(g_{\phi, x}(\epsilon))\big\rVert^{2}
\end{equation}
in the real-valued case \eqref{eq:dec_gauss} with $\alpha=1/\sigma_X^{2}$, and to
\begin{equation}\label{eq:binary_recon}
    \sum_{d=1}^{D}
    \Big[
      (x)_d\log\big(\mu_m(g_{\phi, x}(\epsilon))\big)_d
      + \big(1-(x)_d\big)\log\big(1-\mu_m(g_{\phi, x}(\epsilon))\big)_d
    \Big]
\end{equation}
in the binary case \eqref{eq:dec_bern}. Only this term differs between the two
decoders, all remaining terms of $\hat{\mathcal L}^{\mathrm{col}}$ below are
unaffected.

\begin{rem}\label{rem:alpha}
Eq.~\eqref{eq:real_recon} explains why we introduce $\sigma_X^{2}$ as an
explicit hyperparameter instead of fixing $\sigma_X^{2}=1$, as
\citet{jiang_variational_2017} do. In practice, VaDE-style models often
benefit from upweighting the reconstruction term. This is commonly implemented by multiplying the reconstruction loss by a constant $\alpha$, with the consequence that the optimization objective loses its probabilistic interpretation. Setting $\alpha = 1/\sigma_X^{2}$ achieves
the same effect \emph{within} the model.
\end{rem}

The second expectation is approximated by
\begin{align*}
    &\mathbb{E}_{q^{Z|X=x}\mathbb{P}^{C|Z}}\left[\log\mathbb{P}^{Z|C}\right] \quad \text{(MC Estim.)}\\
    \approx&\mathbb{E}_{\mathbb{P}^{C|Z=z}}\big[\log\mathbb{P}^{Z|C}(z|C)\big] \qquad (\text{Repara. Trick})\\
    =& \sum_{c=1}^{K} \mathbb{P}^{C|Z}(c|g_{\phi, x}(\epsilon))\log\mathbb{P}^{Z|C}(g_{\phi, x}(\epsilon)| c) \\
    =& -\sum_{c=1}^{K}\bigg[ \mathbb{P}^{C|Z}(c|g_{\phi, x}(\epsilon))\bigg(\frac{L}{2}\log(2\pi)+ \sum_{l=1}^{L}\log\big(\sigma_{\theta_2}(c)\big)_l \\
    &\quad +\frac{1}{2}\sum_{l=1}^{L}\frac{\big[\big(\mu_{\theta_1}(c)\big)_l-\big(g_{\phi, x}(\epsilon)\big)_{l}\big]^{2}}{\big(\sigma^2_{\theta_2}(c)\big)_l}\bigg)\bigg] \qquad (\text{Eq. (\ref{eq:repara_func})}) \\
    =& -\sum_{c=1}^{K}\bigg[ \mathbb{P}^{C|Z}(c|g_{\phi, x}(\epsilon))\bigg(\frac{L}{2}\log(2\pi)+ \sum_{l=1}^{L}\log\big(\sigma_{\theta_2}(c)\big)_l \\
    &\quad +\frac{1}{2}\sum_{l=1}^{L}\frac{\big(\sigma^2_{\phi_2}(x)\big)_{l}}{\big(\sigma^2_{\theta_2}(c)\big)_{l}}\epsilon_l^2
    +\frac{1}{2}\sum_{l=1}^{L}\frac{\big[\big(\mu_{\theta_1}(c)\big)_l-\big(\mu_{\phi_1}(x)\big)_{l}\big]^{2}}{\big(\sigma^2_{\theta_2}(c)\big)_l} \\
    &\quad - \sum_{l=1}^{L}\frac{\big[\big(\mu_{\theta_1}(c)\big)_l-\big(\mu_{\phi_1}(x)\big)_{l}\big]\big(\sigma_{\phi_2}(x)\big)_{l}\epsilon_l}{\big(\sigma^2_{\theta_2}(c)\big)_l}\bigg)\bigg].
\end{align*}

For the third expectation, we obtain
\begin{align*}
    &\mathbb{E}_{q^{Z|X=x}\mathbb{P}^{C|Z}}\left[\log\mathbb{P}^{C}\right]
    = \int_z q^{Z|X}(z|x)\bigg[\sum_{c=1}^{K} \mathbb{P}^{C|Z}(c|z)\log\mathbb{P}^{C}(c)\bigg]dz \\
    \approx& \sum_{c=1}^{K} \mathbb{P}^{C|Z}(c|g_{\phi, x}(\epsilon))\log\mathbb{P}^{C}(c),
\end{align*}
and the fourth expectation evaluates to
\begin{align*}
        \mathbb{E}_{q^{Z|X=x}}\big[\log q^{Z|X=x}\big]
        =& -\frac{1}{2}
        \left[
        L + L\log(2\pi)
        + 2\sum_{l=1}^{L}\log\big(\sigma_{\phi_2}(x)\big)_{l}
        \right].
\end{align*}
Note this term is evaluated analytically in some implementations, as done here, and estimated by Monte Carlo sampling in others. Since it is 
available in closed form and independent of the kernel, this choice does not affect the comparison in Section~\ref{sec:implemented}.

Finally, the fifth expectation is approximated as follows
\begin{align*}
&\mathbb{E}_{q^{Z|X=x}\mathbb{P}^{C|Z}}\left[\log\mathbb{P}^{C|Z}\right]
= \int_z q^{Z|X}(z|x)\bigg[\sum_{c=1}^{K} \mathbb{P}^{C|Z}(c| z)\log \mathbb{P}^{C|Z}(c|z)\bigg]dz \\
 \approx& \sum_{c=1}^{K} \mathbb{P}^{C|Z}(c|g_{\phi, x}(\epsilon))\log \mathbb{P}^{C|Z}(c|g_{\phi, x}(\epsilon)).
\end{align*}

As stated in \citet[Eq.~(16)]{jiang_variational_2017}, $\mathbb{P}^{C|Z}(c|z)$ can be calculated by
\begin{equation*}
\mathbb{P}^{C|Z}(c|z) = \frac{\mathbb{P}^{Z|C}(z|c)\mathbb{P}^{C}(c)}{\sum_{c'=1}^{K}\mathbb{P}^{Z|C}(z|c')\mathbb{P}^{C}(c')}.
\end{equation*}

\section{Closed-Form Solution for $q_{GM}^{C|X=x}$}\label{app:GM_analytical}
By Bayes' theorem,
\begin{equation*}
    \log\mathbb P^{C|Z}(c\mid z)
    = \log\mathbb{P}^{C}(c)
    + \log\mathbb P^{Z|C}(z\mid c)
    - \log\mathbb P^{Z}(z).
\end{equation*}
Thus, with $a_c$ as defined in Proposition~\ref{prop:best_zind_gamma},
\begin{equation*}
    a_c
    = \mathbb E_{q^{Z|X=x}}
      \big[\log\mathbb P^{C|Z}(c\mid Z)\big]
    = \log\mathbb{P}^{C}(c)+b_c-M,
\end{equation*}
where
\begin{equation*}
    b_c := \mathbb E_{q^{Z|X=x}}
           \big[\log\mathbb P^{Z|C=c}\big],
    \qquad
    M := \mathbb E_{q^{Z|X=x}}
         \big[\log\mathbb P^{Z}\big].
\end{equation*}
Under Assumptions~\ref{assu_gmm} and~\ref{assu_q_Z_under_X},
$b_c$ is available in closed form:
\begin{align*}
    b_c
    &= -\frac L2\log(2\pi)
       -\sum_{l=1}^{L}\log\big(\sigma_{\theta_2}(c)\big)_l\\
    &\quad
       -\frac12\sum_{l=1}^{L}
       \frac{
           \big((\mu_{\theta_1}(c))_l-(\mu_{\phi_1}(x))_l\big)^2
           +\big(\sigma_{\phi_2}(x)\big)_l^2
       }{
           \big(\sigma_{\theta_2}(c)\big)_l^2
       }.
\end{align*}
Although $M$ is generally not available in closed form, it does not
depend on $c$ and therefore cancels in the normalization of
$q_{GM}^{C|X=x}$:
\begin{equation*}
    q_{GM}^{C|X=x}(c)
    = \frac{\exp(a_c)}{\sum_{c'}\exp(a_{c'})}
    = \frac{\mathbb{P}^{C}(c)\exp(b_c)}
           {\sum_{c'}\mathbb{P}^{C}(c')\exp(b_{c'})}.
\end{equation*}
Consequently, $q_{GM}^{C|X=x}$ can be evaluated exactly without
Monte Carlo approximation.

\subsection{Alternative Representation of $\mathcal L_{q_{GM}^{C|X=x}}$}\label{app:alter_rep:gm}
Unlike $q_{GM}^{C|X=x}$, the kernel gap
$\Delta_{q_{GM}^{C|X=x}}$ is generally not available in closed form
because it depends on $M$. However, $\mathcal L^{\mathrm{col}}$
contains the same term, which cancels in the difference
$\mathcal L_{q_{GM}^{C|X=x}}
=\mathcal L^{\mathrm{col}}-\Delta_{q_{GM}^{C|X=x}}$.
This yields an alternative representation that requires Monte Carlo
approximation only for the reconstruction term~\eqref{eq:recon}. We do not use this
representation in our experiments because we preserve the additive
structure of Proposition~\ref{general:ELBO_decomposition} to monitor $\mathcal L^{\mathrm{col}}$ and $\Delta_{q_{GM}^{C|X=x}}$ separately.

Using Eq.~\eqref{eq:GM-gap}, we obtain
\begin{align*}
    \Delta_{q_{GM}^{C|X=x}}
    &= -\log\sum_{c=1}^{K}\exp(a_c)\\
    &= -\log\sum_{c=1}^{K}
       \exp\left(\log\mathbb{P}^{C}(c)+b_c-M\right)\\
    &= M-\log\sum_{c=1}^{K}\mathbb{P}^{C}(c)\exp(b_c).
\end{align*}

Next, Bayes' theorem gives
\begin{equation*}
    \log\mathbb{P}^{Z\mid X=x}
    = \log\mathbb{P}^{X|Z}(x|Z)
      +\log\mathbb{P}^{Z}
      -\log\mathbb{P}^{X=x}.
\end{equation*}
Substituting this identity into the definition of the collapsed ELBO
yields
\begin{align*}
    \mathcal L^{\mathrm{col}}
    &= \log\mathbb{P}^{X=x}
       -D_{\mathrm{KL}}\!\big(
           q^{Z\mid X=x}\,\big\|\,\mathbb{P}^{Z\mid X=x}
       \big)\\
    &= \log\mathbb{P}^{X=x}
       -\mathbb{E}_{q^{Z\mid X=x}}\!\left[
           \log q^{Z\mid X=x}
       \right]
       +\mathbb{E}_{q^{Z\mid X=x}}\!\left[
           \log\mathbb{P}^{Z\mid X=x}
       \right]\\
    &= \mathbb{E}_{q^{Z\mid X=x}}\!\left[
           \log\mathbb{P}^{X|Z}(x|Z)
       \right]
       -\mathbb{E}_{q^{Z\mid X=x}}\!\left[
           \log q^{Z\mid X=x}
       \right]
       +M.
\end{align*}
Subtracting $\Delta_{q_{GM}^{C|X=x}}$ therefore eliminates $M$ and gives
\begin{equation*}
    \begin{aligned}
        \mathcal L_{q_{GM}^{C|X=x}}
        &= \mathbb{E}_{q^{Z\mid X=x}}\!\left[
               \log\mathbb{P}^{X|Z}(x|Z)
           \right]
           -\mathbb{E}_{q^{Z\mid X=x}}\!\left[
               \log q^{Z\mid X=x}
           \right]
           +\log\sum_{c=1}^{K}\mathbb{P}^{C}(c)\exp(b_c).
    \end{aligned}
\end{equation*}
The expectation
$\mathbb{E}_{q^{Z\mid X=x}}\!\left[\log q^{Z\mid X=x}\right]$
is available in closed form, as shown in
Appendix~\ref{app:mc_new_elbo}, and each $b_c$ is given analytically
above. Hence, only the reconstruction term
$\mathbb{E}_{q^{Z\mid X=x}}\!\left[
\log\mathbb{P}^{X|Z}(x|Z)\right]$
requires Monte Carlo approximation.

\section{Bias of $\Delta_{\hat q^{C|X=x}_{AM}}$}\label{app:bias_AM}
In the following, we write $E = E^{(1:S_{MF})}$ for simplicity.
First, note that the estimator $\hat q_{AM}^{C\mid X=x}(E)$ is unbiased:
\[
    \mathbb E_{p(E)}\!\left[
        \hat q_{AM}^{C\mid X=x}(E)
    \right]
    = q_{AM}^{C\mid X=x}.
\]

Recall that $a_c$ is defined in Proposition~\ref{prop:best_zind_gamma} as
\begin{equation*}
    a_c
    = \mathbb E_{q^{Z|X=x}}
      \big[\log\mathbb P^{C|Z}(c\mid Z)\big].
\end{equation*}
The definition of the kernel gap in~\eqref{eq:kernel_gap}
gives, for each realization $\epsilon$ of $E$,
\begin{align*}
    \Delta_{\hat q_{AM}^{C\mid X=x}(\epsilon)}
    &= \sum_{c=1}^{K}{\hat q_{AM}^{C\mid X=x}(c; \epsilon)}
       \left(
           \log \hat q_{AM}^{C\mid X=x}(c; \epsilon)-a_c
       \right)\\
    &= \sum_{c=1}^{K}{\hat q_{AM}^{C\mid X=x}(c; \epsilon)}
       \log\frac{
           \hat q_{AM}^{C\mid X=x}(c; \epsilon)
       }{
           q_{AM}^{C\mid X=x}(c)
       }
       +\sum_{c=1}^{K}{\hat q_{AM}^{C\mid X=x}(c; \epsilon)}
       \left(
           \log q_{AM}^{C\mid X=x}(c)-a_c
       \right)\\
    &= D_{\mathrm{KL}}\!\left(
           \hat q_{AM}^{C\mid X=x}(\epsilon)
           \,\big\|\,
           q_{AM}^{C\mid X=x}
       \right)
       +\sum_{c=1}^{K}
       \hat q_{AM}^{C\mid X=x}(c; \epsilon)
       \left(
           \log q_{AM}^{C\mid X=x}(c)-a_c
       \right).
\end{align*}
Taking the expectation with respect to $p(E)$ and using the
unbiasedness of $\hat q_{AM}^{C\mid X=x}(E)$ yields
\begin{align*}
    \mathbb E_{p(E)}\!\left[
        \Delta_{\hat q_{AM}^{C\mid X=x}(E)}
    \right]
    &= \mathbb E_{p(E)}\!\left[
        D_{\mathrm{KL}}\!\left(
            \hat q_{AM}^{C\mid X=x}(E)
            \,\big\|\,
            q_{AM}^{C\mid X=x}
        \right)
       \right]\\
    &\quad
       +\sum_{c=1}^{K}
       q_{AM}^{C\mid X=x}(c)
       \left(
           \log q_{AM}^{C\mid X=x}(c)-a_c
       \right).
\end{align*}
The last sum equals $\Delta_{q_{AM}^{C\mid X=x}}$. Since
$\mathbb E_{p(E)}\!\left[D_{\mathrm{KL}}\!\left(\hat q_{AM}^{C\mid X=x}(E)\,\big\|\,q_{AM}^{C\mid X=x}\right)\right]$
is generally non-zero, $\Delta_{\hat q_{AM}^{C\mid X=x}(E)}$ is biased.
    
\section{Proofs}\label{app:proofs}

    \subsection{Proof of Lemma~\ref{chain_rule_KLDiv}}\label{app:proof:chain}
    \begin{proof}
    It holds pointwise that
    \[
    \log\frac{\mu^Z\mu^{C|Z}}{\nu^{Z}\nu^{C|Z}}=\log\frac{\mu^Z}{\nu^Z} + \log \frac{\mu^{C|Z}}{\nu^{C|Z}}.
    \]
    Taking the expectation with respect to $\mu^{Z,C}$ yields
    \begin{align*}
    D_{\mathrm{KL}}(\mu^{Z,C}\parallel \nu^{Z,C})=&\int_z\sum_c \mu^Z(z)\mu^{C|Z}(c|z)\log\frac{\mu^Z(z)}{\nu^Z(z)}dz \\
    &+\int_z\sum_c\mu^Z(z)\mu^{C|Z}(c|z)\log\frac{\mu^{C|Z}(c|z)}{\nu^{C|Z}(c|z)}dz.
    \end{align*}
    In the first summand, the logarithm does not depend on $c$ and, hence, it equals $D_{\mathrm{KL}}(\mu^Z\parallel \nu^Z)$. For the second summand we get
    \begin{align*}
    \int_z\sum_c\mu^Z(z)\mu^{C|Z}(c|z)\log\frac{\mu^{C|Z}(c|z)}{\nu^{C|Z}(c|z)}dz&=\int_z\mu^Z(z)\left[\sum_c\mu^{C|Z}(c|z)\log\frac{\mu^{C|Z}(c|z)}{\nu^{C|Z}(c|z)}\right]dz\\
    &=\mathbb E_{\mu^Z}\left[D_{\mathrm{KL}}(\mu^{C|Z}\parallel \nu^{C|Z})\right],
    \end{align*}
    yielding the claim.
    \end{proof}

    \subsection{Proof of Proposition~\ref{general:ELBO_decomposition}}\label{app:proof:general}
    \begin{proof}
    With factorization \eqref{eq:family_intro} and Lemma~\ref{chain_rule_KLDiv} we set, in the notation of the Lemma,
    \[
    \mu^{Z,C}:=q^{Z,C|X=x}=q^{Z|X=x}\gamma_x^{C|Z},\qquad \nu^{Z,C}:=\mathbb{P}^{Z,C|X=x},
    \]
    and obtain
    \[
    D_{\mathrm{KL}}(q^{Z,C|X=x}\parallel \mathbb{P}^{Z,C|X=x})=D_{\mathrm{KL}}(\mu^Z\parallel \nu^Z)+\mathbb E_{\mu^Z}\left[D_{\mathrm{KL}}(\mu^{C|Z} \parallel \nu^{C|Z})\right].
    \]
    Now by definition $\nu^Z=\mathbb{P}^{Z|X=x}$ and $\nu^{C|Z}=\mathbb{P}^{C|Z, X=x}$. Since $C \perp X | Z$ (see Figure~\ref{fig:czx-bn}) it follows that $\nu^{C|Z}= \mathbb{P}^{C|Z}$.
    For $\mu^{Z,C}$ we get
    \[
    \mu^Z(z)=\sum_cq^{Z|X}(z|x)\gamma_x^{C|Z}(c|z)=q^{Z|X}(z|x),
    \]
    and with this
    \[
    \mu^{C|Z}(c|z)=\frac{\mu^{Z,C}(z,c)}{\mu^Z(z)}=\frac{q^{Z|X}(z|x)\gamma_x^{C|Z}(c|z)}{q^{Z|X}(z|x)} = \gamma_x^{C|Z}(c|z).
    \]
    Inserting into the above identity yields
    \begin{align*}
    &D_{\mathrm{KL}}(q^{Z,C|X=x}\parallel \mathbb{P}^{Z,C|X=x})\\
    =&D_{\mathrm{KL}}(q^{Z|X=x}\parallel \mathbb{P}^{Z|X=x})+\mathbb E_{q^{Z|X=x}}\left[D_{\mathrm{KL}}(\gamma_x^{C|Z}\parallel \mathbb{P}^{C|Z})\right],
    \end{align*}
    which together with \eqref{eq:ELBO} is the claim. Non-negativity of $\Delta_{\gamma_x^{C|Z}}$ is immediate, being an expectation of KL divergences.
    \end{proof}

    \subsection{Proof of Lemma~\ref{lem:cluster_assignment}}\label{app:proof:lem:cluster_assignment}
    \begin{proof}
    	The Lemma follows directly from Pinsker's inequality (see \citet[Lemma 2.5 (i)]{tsybakov_introduction_2009}).
    	\begin{align*}
    	    \epsilon &> \sqrt{\frac{1}{2}	D_{\mathrm{KL}}(q^{Z|X=x}||\mathbb{P}^{Z|X=x})} \qquad\text{(Pinsker's ineq.)}\\
    		&\geq \delta(q^{Z|X=x}, \mathbb{P}^{Z|X=x})\\
    		&= \frac{1}{2}\int_z \left|q^{Z|X}(z|x) - \mathbb{P}^{Z|X}(z|x)\right|dz \qquad \left(\mathbb{P}^{C|Z}(c|z) \in [0, 1], \sum_{c=1}^{K}\mathbb{P}^{C|Z}(c|z)=1\right)\\
    		&= \sum_{c=1}^{K}\frac{1}{2}\int_z \left|q^{Z|X}(z|x) - \mathbb{P}^{Z|X}(z|x)\right|\cdot \mathbb{P}^{C|Z}(c|z)dz \qquad \text{(Triangle ineq.)}\\
    		&\geq \sum_{c=1}^{K}\frac{1}{2}\left|\int_z (q^{Z|X}(z|x) - \mathbb{P}^{Z|X}(z|x))\cdot\mathbb{P}^{C|Z}(c|z)dz\right| \\
    		&=  \sum_{c=1}^{K}\frac{1}{2}\left|\mathbb{E}_{q^{Z|X=x}}[\mathbb{P}^{C|Z}(c|Z)]- \mathbb{E}_{ \mathbb{P}^{Z|X=x}}[\mathbb{P}^{C|Z}(c|Z)]\right|\\
    		&=\delta\!\Big( q^{C|X=x}_{AM},\; \mathbb{P}^{C|X=x} \Big).
    	\end{align*}
    \end{proof}

    \subsection{Proof of Proposition~\ref{prop:small_zind_kernel_gap}}\label{app:proof:small_zind_kernel_gap}
   \begin{proof}
    For fixed $z$, Pinsker's
    inequality (see \citet[Lemma 2.5 (i)]{tsybakov_introduction_2009}), applied to
    the two distributions $q^{C|X=x}$ and $\mathbb{P}^{C|Z=z}$ on
    $\{1,2,\ldots,K\}$, gives
    \begin{equation*}
        \delta\!\left(q^{C|X=x},\mathbb{P}^{C|Z=z}\right)^{2}
        \le \frac{1}{2} D_{\mathrm{KL}}\!\left(q^{C|X=x}||\mathbb{P}^{C|Z=z}\right).
    \end{equation*}
    Integrating with respect to $q^{Z|X=x}$ and using the definition of the
    kernel gap in~\eqref{eq:kernel_gap} yields
    \begin{equation}\label{eq:pinsker}
        \int_{z}q^{Z|X}(z|x)
        \delta\!\left(q^{C|X=x},\mathbb{P}^{C|Z=z}\right)^{2}dz
        \le \frac{1}{2}\Delta_{q^{C|X=x}},
    \end{equation}
    and the same bound holds with $z$ and $q^{Z|X}(z|x)$ replaced by $z'$ and
    $q^{Z'|X}(z'|x)$, since $z'$ is an independent copy of $z$. Because the total
    variation distance of Definition~\ref{def:tv_distance} satisfies the triangle
    inequality and is symmetric, we have 
    \begin{align*}
        &\delta\!\left(\mathbb{P}^{C|Z=z},\mathbb{P}^{C|Z'=z'}\right)^{2}
        \leq \left(\delta\!\left(q^{C|X=x},\mathbb{P}^{C|Z=z}\right) + \delta\!\left(q^{C|X=x},\mathbb{P}^{C|Z'=z'}\right)\right)^2.
    \end{align*}
    Moreover, for all $a,b\ge 0$, the squared QM-AM inequality gives $(a+b)^{2}\le 2a^{2}+2b^{2}$. With that, we obtain for every pair $(z,z')$
    \begin{align*}
        &\delta\!\left(\mathbb{P}^{C|Z=z},\mathbb{P}^{C|Z'=z'}\right)^{2}
        \leq \left(\delta\!\left(q^{C|X=x},\mathbb{P}^{C|Z=z}\right) + \delta\!\left(q^{C|X=x},\mathbb{P}^{C|Z'=z'}\right)\right)^2
        \\
        \le& 2\,\delta\!\left(q^{C|X=x},\mathbb{P}^{C|Z=z}\right)^{2}
          + 2\,\delta\!\left(q^{C|X=x},\mathbb{P}^{C|Z'=z'}\right)^{2}.
    \end{align*}
    
    Integrating this pointwise inequality against
    $q^{Z|X}(z|x)q^{Z'|X}(z'|x)$, gives
    \begin{align*}
        &\int_{z}q^{Z|X}(z|x)\int_{z'}q^{Z'|X}(z'|x)
        \delta\!\left(\mathbb{P}^{C|Z=z},\mathbb{P}^{C|Z'=z'}\right)^{2}dz'dz\\
        \le&  2\,\int_{z}q^{Z|X}(z|x)\delta\!\left(q^{C|X=x},\mathbb{P}^{C|Z=z}\right)^{2}dz\\
          +& 2\,\int_{z'}q^{Z'|X}(z'|x)\delta\!\left(q^{C|X=x},\mathbb{P}^{C|Z'=z'}\right)^{2}dz'
        \\
        \le& 2\cdot\frac{1}{2}\Delta_{q^{C|X=x}}
           + 2\cdot\frac{1}{2}\Delta_{q^{C|X=x}},
    \end{align*}
    where in the last step, we used Eq.~\eqref{eq:pinsker}.

    Assume now $\Delta_{q^{C|X=x}} = 0$. Then the right-hand side
    of the inequality above vanishes, and since the integrand is non-negative, it follows that
    \begin{equation*}
        \delta\!\left(\mathbb{P}^{C|Z=z},\mathbb{P}^{C|Z'=z'}\right) = 0
        \qquad\text{for } \left(q^{Z|X=x}\otimes q^{Z'|X=x}\right)\text{-almost every } (z,z').
    \end{equation*}
    As the total variation distance of Definition~\ref{def:tv_distance} is a
    metric, this means $\mathbb{P}^{C|Z=z} = \mathbb{P}^{C|Z'=z'}$ for almost
    every such pair. Hence $f_c(Z) := \mathbb{P}^{C|Z}(c|Z)$ is $q^{Z|X=x}$-almost
    surely constant for every $c \in \{1, 2, \ldots, K\}$.

    By Assumption~\ref{assu_q_Z_under_X}, $q^{Z|X=x}$ is Gaussian and therefore
    admits a strictly positive density on $\mathbb{R}^L$. Consequently, $f_c(z)$
    is constant for Lebesgue-almost every $z \in \mathbb{R}^L$.

    Finally, $f_c(z)$ is the responsibility of a Gaussian mixture model and hence
    continuous on $\mathbb{R}^L$. A continuous function that is constant almost
    everywhere is constant everywhere, so $f_c(z)$ is constant for all
    $z \in \mathbb{R}^L$.
    \end{proof}

    \subsection{Proof of Lemma~\ref{lem:expectation_mc_extra}}\label{app:proof:lem:mc}
    \begin{proof}
   By definition, the only difference between $\hat{\mathcal L}_{\mathrm{an}}$ and $\hat{\mathcal L}^{\mathrm{col}}$ lies in the way the term $\mathbb{E}_{q^{Z,C| X}}[\log\mathbb{P}^{Z| C}]$ is treated. We may therefore write
    \begin{equation*}
        \hat{\mathcal L}_{\mathrm{an}}(\epsilon)
        = \hat{\mathcal L}^{\mathrm{col}}(\epsilon) - \Delta_{MC}(\epsilon),
    \end{equation*}
    where
    \begin{align*}
    \Delta_{MC}(\epsilon):=
           \mathbb{E}_{\mathbb{P}^{C|Z=z}}\big[\log\mathbb{P}^{Z|C}(z|C)\big]
           - \mathbb{E}_{\mathbb{P}^{C|Z=z}}\big[\mathbb{E}_{q^{Z|X=x}}\big[\log \mathbb{P}^{Z|C}\big]\big],
    \end{align*}
    with $z=g_{\phi,x}(\epsilon)$. $\Delta_{MC}$ is the difference between two versions of the term $\mathbb{E}_{q^{Z,C| X}}[\log\mathbb{P}^{Z| C}]$: in the first, both $\mathbb{P}^{C|Z}$ and $\log\mathbb{P}^{Z| C}$ are evaluated at the same sample, whereas in the second $\mathbb{P}^{C|Z}$ is evaluated at the sample while $\log\mathbb{P}^{Z| C}$ is integrated analytically.

    Next, we investigate both versions individually,
    \begin{align*}
        &\mathbb{E}_{\mathbb{P}^{C|Z=z}}\left[\log \mathbb{P}^{Z|C}(z|C)\right] \quad \text{(Appendix~\ref{app:mc_new_elbo})}\\
        =& -\sum_{c=1}^{K}\bigg[ \mathbb{P}^{C|Z}(c|g_{\phi, x}(\epsilon))\bigg(\frac{L}{2}\log(2\pi)+ \sum_{l=1}^{L}\log\big(\sigma_{\theta_2}(c)\big)_l \\
        \quad& +\frac{1}{2}\sum_{l=1}^{L}\frac{\big(\sigma^2_{\phi_2}(x)\big)_{l}}{\big(\sigma^2_{\theta_2}(c)\big)_{l}}\epsilon_l^2
        +\frac{1}{2}\sum_{l=1}^{L}\frac{\big[\big(\mu_{\theta_1}(c)\big)_l-\big(\mu_{\phi_1}(x)\big)_{l}\big]^{2}}{\big(\sigma^2_{\theta_2}(c)\big)_l} \\
        \quad& - \sum_{l=1}^{L}\frac{\big[\big(\mu_{\theta_1}(c)\big)_l-\big(\mu_{\phi_1}(x)\big)_{l}\big]\big(\sigma_{\phi_2}(x)\big)_{l}\epsilon_l}{\big(\sigma^2_{\theta_2}(c)\big)_l}\bigg)\bigg].
    \end{align*}
    The second version can be rewritten as
    \begin{align*}
        \lefteqn{\mathbb{E}_{\mathbb{P}^{C|Z=z}}\big[\mathbb{E}_{q^{Z|X=x}}\big[\log \mathbb{P}^{Z|C}\big]\big]}\\
         &= -\sum_{c=1}^{K} \bigg[\mathbb{P}^{C|Z}(c|g_{\phi, x}(\epsilon))\bigg(\frac{L}{2} \,\log(2\pi)
         + \sum_{l=1}^{L} \log \big(\sigma_{\theta_2}(c)\big)_{l}
         +\frac{1}{2}\sum_{l=1}^{L}\frac{\big(\sigma^2_{\phi_2}(x)\big)_{l}}{\big(\sigma^2_{\theta_2}(c)\big)_{l}} \\
         &\quad + \frac{1}{2}\sum_{l=1}^{L}\frac{\big[\big(\mu_{\theta_1}(c)\big)_l - \big(\mu_{\phi_1}(x)\big)_l\big]^{2}}{\big(\sigma^2_{\theta_2}(c)\big)_l}\bigg)\bigg].
    \end{align*}

    Therefore,
     \begin{align*}
            &\Delta_{MC}(\epsilon) = \sum_{c=1}^{K} \mathbb{P}_{\theta, \pi}^{C|Z}(c|g_{\phi, x}(\epsilon))\bigg[\sum_{l=1}^{L}\frac{\big[\big(\mu_{\theta_1}(c)\big)_l-\big(\mu_{\phi_1}(x)\big)_{l}\big]\big(\sigma_{\phi_2}(x)\big)_{l}\epsilon_l}{\big(\sigma^2_{\theta_2}(c)\big)_l}
            + \frac{1}{2}\sum_{l=1}^{L}\frac{\big(\sigma^2_{\phi_2}(x)\big)_{l}}{\big(\sigma^2_{\theta_2}(c)\big)_{l}}(1-\epsilon_l^2)\bigg].
    \end{align*}

    Next, we turn to $\mathbb{E}_{p^{E}}\left[\Delta_{MC}(E)\right]$. For that we write
    \begin{align*}
    \Delta_{MC}(\epsilon)
         &= \sum_{c=1}^{K}\bigg(\mathbb{P}^{C|Z}(c|g_{\phi, x}(\epsilon))\log\mathbb{P}^{Z|C}(g_{\phi, x}(\epsilon)|c)-\mathbb{P}^{C|Z}(c|g_{\phi, x}(\epsilon))\mathbb{E}_{p^{E}}\big[\log \mathbb{P}^{Z|C}(g_{\phi, x}(E)|c)\big]\bigg).
    \end{align*}
    Taking the expectation over $p^{E}$ therefore gives
    \begin{align*}
       \mathbb{E}_{p^{E}}\left[\Delta_{MC}(E)\right]
         =& \sum_{c=1}^{K}\bigg(\mathbb{E}_{p^{E}}\left[\mathbb{P}^{C|Z}(c|g_{\phi, x}(E))\log\mathbb{P}^{Z|C}(g_{\phi, x}(E)|c)\right]\\
         -&\mathbb{E}_{p^{E}}\left[\mathbb{P}^{C|Z}(c|g_{\phi, x}(E))\right]\mathbb{E}_{p^{E}}\left[\log \mathbb{P}^{Z|C}(g_{\phi, x}(E)|c)\right]\bigg) \\
         =& \sum_{c=1}^{K} \operatorname{Cov}_{p^{E}}\left(\mathbb{P}^{C|Z}(c|g_{\phi,x}(E)), \log \mathbb{P}^{Z|C}(g_{\phi,x}(E)|c)\right).
    \end{align*}
    \end{proof}

    \subsection{Proof of Proposition~\ref{prop:sandwich}}\label{app:proof:prop:sandwich}
    \begin{proof}
    Note that the covariance is invariant under the addition of a constant. Since $\log\mathbb{P}^{C}(c)$ does not depend on the integration variable, we obtain
    \begin{align*}
            \mathbb{E}_{p^{E}}\left[\Delta_{MC}(E)\right]
           &=\sum_{c=1}^{K} \operatorname{Cov}_{p^{E}}\left(\mathbb{P}^{C|Z}(c|g_{\phi,x}(E)), \log \mathbb{P}^{Z|C}(g_{\phi,x}(E)|c)\right)\\
           =&\sum_{c=1}^{K} \operatorname{Cov}_{p^{E}}\left(\mathbb{P}^{C|Z}(c|g_{\phi,x}(E)), \log \mathbb{P}^{C}(c) + \log \mathbb{P}^{Z|C}(g_{\phi,x}(E)|c)\right)\\
           =& \sum_{c=1}^{K} \operatorname{Cov}_{q^{Z|X=x}}\left(\mathbb{P}^{C|Z}(c|Z), \log \mathbb{P}^{C}(c) + \log \mathbb{P}^{Z|C}(Z|c)\right),
    \end{align*}
    where in the last step we have reversed the reparameterization trick for notational convenience.
    
    Expanding the covariance and writing the resulting expectations as integrals, where $z'$ denotes a second, independent copy of the integration variable, yields
    \begin{align*}
           &\sum_{c=1}^{K} \operatorname{Cov}_{q^{Z|X=x}}\left(\mathbb{P}^{C|Z}(c|Z), \log \mathbb{P}^{C}(c) + \log \mathbb{P}^{Z|C}(Z|c)\right)\\
           =&\sum_{c=1}^{K} \bigg(\mathbb{E}_{q^{Z|X=x}}\left[\mathbb{P}^{C|Z}(c|Z)\left(\log \mathbb{P}^{C}(c) + \log \mathbb{P}^{Z|C}(Z|c)\right)\right]\\
           -& \mathbb{E}_{q^{Z|X=x}}\big[\mathbb{P}^{C|Z}(c|Z)\big]\mathbb{E}_{q^{Z|X=x}}\left[\log \mathbb{P}^{C}(c) + \log \mathbb{P}^{Z|C}(Z|c)\right]\bigg)\\
            =&\sum_{c=1}^{K} \bigg(\int_z q^{Z|X}(z|x)\mathbb{P}^{C|Z}(c|z)\left(\log \mathbb{P}^{C}(c) + \log \mathbb{P}^{Z|C}(z|c)\right)dz\\
           -& \int_z q^{Z|X}(z|x)\mathbb{P}^{C|Z}(c|z)dz \quad \int_{z'} q^{Z'|X}(z'|x)\left(\log \mathbb{P}^{C}(c) + \log \mathbb{P}^{Z'|C}(z'|c)\right)dz'\bigg)\\
           =&\int_{z}q^{Z|X}(z|x)\int_{z'}q^{Z'|X}(z'|x) \sum_{c=1}^{K} \mathbb{P}^{C|Z}(c|z)\\
           &\left(\left(\log \mathbb{P}^{C}(c) + \log \mathbb{P}^{Z|C}(z|c)\right) - \left(\log \mathbb{P}^{C}(c) + \log \mathbb{P}^{Z'|C}(z'|c)\right)\right)dz'dz \; \text{(Bayes, see below)}\\
           = &\int_{z}q^{Z|X}(z|x)\int_{z'}q^{Z'|X}(z'|x) \sum_{c=1}^{K} \mathbb{P}^{C|Z}(c|z)
           \left(\log \mathbb{P}^{C|Z}(c|z) - \log \mathbb{P}^{C|Z'}(c|z')\right)dz'dz\\
           =&\int_{z}q^{Z|X}(z|x)\int_{z'}q^{Z'|X}(z'|x) D_{\mathrm{KL}}\left( \mathbb{P}^{C|Z=z}||\mathbb{P}^{C|Z'=z'}\right)dz'dz,
    \end{align*}
    where the interchange of the finite sum and the integrals is justified by Fubini's theorem. The second to last step relies on Bayes' rule in the form
    \begin{align*}
        \log \mathbb{P}^{Z|C} = \log \mathbb{P}^{C|Z}+\log \mathbb{P}^{Z}-\log \mathbb{P}^{C},
    \end{align*}
    together with the observation that the additional terms involving the
    marginal $\log\mathbb{P}^{Z}$ cancel,
    \begin{align*}
        &\int_{z}q^{Z|X}(z|x)\int_{z'}q^{Z'|X}(z'|x) \sum_{c=1}^{K} \mathbb{P}^{C|Z}(c|z) \left(\log \mathbb{P}^{Z}(z)-\log \mathbb{P}^{Z'}(z')\right)dz'\;dz\\
        =&\int_{z}q^{Z|X}(z|x)\int_{z'}q^{Z'|X}(z'|x) \left(\log \mathbb{P}^{Z}(z)-\log \mathbb{P}^{Z'}(z')\right)dz'\;dz\\
        =&\int_{z}q^{Z|X}(z|x) \log \mathbb{P}^{Z}(z)dz- \int_{z'}q^{Z'|X}(z'|x)\log\mathbb{P}^{Z'}(z')dz'\\
        =& 0.
    \end{align*}

   We can rewrite the term further as follows,
    \begin{align*}
        &\int_{z}q^{Z|X}(z|x)\int_{z'}q^{Z'|X}(z'|x)
        D_{\mathrm{KL}}\left(
            \mathbb{P}^{C|Z=z}||\mathbb{P}^{C|Z'=z'}
        \right)dz'dz\\
        =&\int_{z}q^{Z|X}(z|x)
        \sum_{c=1}^{K}\mathbb{P}^{C|Z}(c|z)
        \log \mathbb{P}^{C|Z}(c|z)dz\\
        -&\int_{z}q^{Z|X}(z|x)\int_{z'}q^{Z'|X}(z'|x)
        \sum_{c=1}^{K}\mathbb{P}^{C|Z}(c|z)
        \log \mathbb{P}^{C|Z'}(c|z')dz'dz\\
        =&\int_{z}q^{Z|X}(z|x)
        \sum_{c=1}^{K}\mathbb{P}^{C|Z}(c|z)
        \log \mathbb{P}^{C|Z}(c|z)dz\\
        -&\sum_{c=1}^{K}
        \int_{z}q^{Z|X}(z|x)\mathbb{P}^{C|Z}(c|z)dz
        \int_{z'}q^{Z'|X}(z'|x)
        \log \mathbb{P}^{C|Z'}(c|z')dz'\\
        =&\int_{z}q^{Z|X}(z|x)
        \sum_{c=1}^{K}\mathbb{P}^{C|Z}(c|z)
        \log \mathbb{P}^{C|Z}(c|z)dz
        -\sum_{c=1}^{K}q_{AM}^{C|X}(c|x)a_c,
    \end{align*}
    where $q_{AM}^{C|X}(c|x)$ is defined in Eq.~\eqref{eq:AM} and $a_c$ in
    Proposition~\ref{prop:best_zind_gamma}. Furthermore, employing Eqs.~\eqref{eq:GM} and~\eqref{eq:GM-gap}, we obtain
    \[
        a_c
        =
        \log q_{GM}^{C\mid X=x}(c|x)
        -
        \Delta_{q_{GM}^{C\mid X=x}}.
    \]
    Since $\sum_{c=1}^{K}q_{AM}^{C|X}(c|x)=1$, substituting this identity
    into the expression above gives
    \begin{align*}
        &\Delta_{q_{GM}^{C\mid X=x}}
        +\int_{z}q^{Z|X}(z|x)
        \sum_{c=1}^{K}\mathbb{P}^{C|Z}(c|z)
        \log \mathbb{P}^{C|Z}(c|z)dz\\
        -&\sum_{c=1}^{K}q_{AM}^{C|X}(c|x)
        \log q_{GM}^{C\mid X=x}(c|x)\\
        =&\Delta_{q_{GM}^{C\mid X=x}}
        +\int_{z}q^{Z|X}(z|x)
        \sum_{c=1}^{K}\mathbb{P}^{C|Z}(c|z)
        \log \mathbb{P}^{C|Z}(c|z)dz\\
        -&\int_{z}q^{Z|X}(z|x)
        \sum_{c=1}^{K}\mathbb{P}^{C|Z}(c|z)
        \log q_{GM}^{C\mid X=x}(c|x)dz\\
        =&\Delta_{q_{GM}^{C\mid X=x}}
        +\int_{z}q^{Z|X}(z|x)
        D_{\mathrm{KL}}\left(
            \mathbb{P}^{C|Z=z}||
            q_{GM}^{C\mid X=x}
        \right)dz\\
        \geq&\Delta_{q_{GM}^{C\mid X=x}},
    \end{align*}
    where the final inequality follows from the non-negativity of the
    Kullback-Leibler divergence.
   \end{proof}

\subsection{Proof of Corollary \ref{cor:small_delta_pattern_3}}\label{app:proof:cor:small_delta_pattern_3}
\begin{proof}
The inequality follows directly from Pinsker's inequality \citep[see][Lemma~2.5(i)]{tsybakov_introduction_2009}.
The constancy claim follows analogously to the argument in Appendix~\ref{app:proof:small_zind_kernel_gap}.
\end{proof}

\FloatBarrier

\section{Evidence for the Classification of ELBO Estimators and Cluster-Assignment Rules}\label{class_evid}

All evidence was collected between 30 September and 3 October 2026. Because the referenced implementations may be updated over time, we cannot guarantee that the cited implementation details will remain unchanged.

\begingroup
\setlength{\tabcolsep}{2pt}
\renewcommand{\arraystretch}{1.05}
\setlength{\LTleft}{0pt}
\setlength{\LTright}{0pt}
\setlength{\emergencystretch}{1em}

\begin{longtable}{
    @{}
    >{\raggedright\arraybackslash}p{0.15\textwidth}
    >{\raggedright\arraybackslash}p{0.29\textwidth}
    >{\raggedright\arraybackslash}p{0.17\textwidth}
    >{\raggedright\arraybackslash}p{0.31\textwidth}
    @{}
}

\caption{Evidence supporting the classification in
Table~\ref{tab:estimator_classification}.}
\label{tab:classification_evidence}\\

\toprule
Paper
& Evidence pattern
& Evidence MC
& Evidence cluster assignment rule \\
\midrule
\endfirsthead

\toprule
Paper
& Evidence pattern
& Evidence MC
& Evidence cluster assignment rule \\
\midrule
\endhead

\midrule
\multicolumn{4}{r}{\footnotesize Continued on the next page.}\\
\endfoot

\bottomrule
\endlastfoot

\citet{manduchi_deep_2022}
&
Eq.~(4);
\href{https://github.com/i6092467/vadesc}
{\texttt{model.py}}, lines 74--79 and 118--119.
&
Paragraph ``Hyperparameters''.
&
Paragraph ``Missing Survival Times'';
\href{https://github.com/i6092467/vadesc}
{\texttt{model.py}}, lines 66--69 and 171.
\\

\citet{falck_multi-facet_2021}
&
Paragraph ``Single-Facet VaDE Trick'' and Theorem~1;
\href{https://github.com/FabianFalck/mfcvae/tree/main}
{\texttt{mfcvae.py}}, lines 376--404 and 451--452.
&
Paragraph ``Multi-facet VaDE Trick'';
\href{https://github.com/FabianFalck/mfcvae/tree/main}
{\texttt{mfcvae.py}}, lines 413--416.
&
Paragraph ``Multi-facet VaDE Trick'';
\href{https://github.com/FabianFalck/mfcvae/tree/main}
{\texttt{mfcvae.py}}, lines 234--237,
\href{https://github.com/FabianFalck/mfcvae/tree/main}
{\texttt{eval\_top10\_cluster\_examples.py}},
lines 31, 123--124, 128, and 158--162.
\\

\citet{hsieh_cavachon_2024}
&
Eq.~(S3);
\href{https://github.com/kuijjerlab/CAVACHON}
{\texttt{KLDivergence.py}}, lines 97--110.
The repository was under development when inspected.
&
\href{https://github.com/kuijjerlab/CAVACHON}
{\texttt{KLDivergence.py}}, line 79.
The broadcast logic implies $S=1$.
&
-
\\

\citet{manduchi_deep_2021}
&
Eq.~(9);
\href{https://github.com/lauramanduchi/DC-GMM}
{\texttt{model.py}}, lines 256--272.
&
\href{https://github.com/lauramanduchi/DC-GMM}
{\texttt{model.py}}, line 232.
&
\href{https://github.com/lauramanduchi/DC-GMM}
{\texttt{main.py}}, lines 393 and 443.
\\

\citet{dilokthanakul_deep_2017}
&
Section~3.2;
\href{https://github.com/Nat-D/GMVAE/tree/version2}
{\texttt{main.lua}}, line 227; and
\texttt{UtilsNetwork.lua}, lines 36--56, 73, and 90.
&
Section~4.2, Figure~4, and Table~1.
&
\href{https://github.com/Nat-D/GMVAE/tree/version2}
{\texttt{main.lua}}, lines 134, 140--141, and 387--390; and
\texttt{UtilsNetwork.lua}, lines 129--132.
\\

\citet{na_deep_2020}
&
Eqs.~(12) and~(15);
\href{https://github.com/byeonghu-na/vae-pu/tree/main}
{\texttt{model.py}}, lines 342--345.
&
\href{https://github.com/byeonghu-na/vae-pu/tree/main}
{\texttt{model.py}}, line 212.
&
Algorithm~1: assignment is performed by a separate classifier; the setting is
not fully unsupervised.
\\

\citet{jiang_variational_2017}
&
Eqs.~(8) and~(16);
\href{https://github.com/slim1017/VaDE/tree/master}
{\texttt{VaDE.py}}, line 136.
&
\href{https://github.com/slim1017/VaDE/tree/master}
{\texttt{VaDE.py}}, line 39.
&
\href{https://github.com/slim1017/VaDE/tree/master}
{\texttt{VaDE\_test\_reuters\_all.py}}, lines 155 and 162; and
\texttt{VaDE\_test\_mnist.py}, lines 124 and 131.
\\

\citet{xu_deep_2024}
&
Eqs.~(7) and~(11);
\href{https://github.com/tkkxgh/DVIMC-mindspore/tree/main}
{\texttt{dvimc\_loss.py}}, lines 66--72, 75, and 107.
&
\href{https://github.com/tkkxgh/DVIMC-mindspore/tree/main}
{\texttt{dvimc\_loss.py}}, line 67.
The broadcast logic implies $S=1$.
&
\href{https://github.com/tkkxgh/DVIMC-mindspore/tree/main}
{\texttt{main.py}}, line 76; and
\texttt{run\_epoch.py}, lines 38--44 and 57.
\\

\citet{xu_beyond_2026}
&
Section~3, paragraph ``Inference Objective'';
\href{https://github.com/zmxu196/ACOVA/tree/main}
{\texttt{acova\_loss.py}}, lines 23--30, 33, 56, and 69.
&
\href{https://github.com/zmxu196/ACOVA/tree/main}
{\texttt{acova\_loss.py}}, line 25.
The broadcast logic implies $S=1$.
&
\href{https://github.com/zmxu196/ACOVA/tree/main}
{\texttt{main.py}}, line 140; and
\texttt{run\_epoch.py}, lines 38--44 and 60.
\\

\citet{courrier_unsupervised_2026}
&
Eq.~(6), Appendix~A.1 (``2nd Term''), and Appendix~B.
No code was published.
&
-
&
-
\\

\citet{you_tc-vade_2025}
&
Eq.~(23) and Section~4.1, p.~28.
No code was published.
&
-
&
Eqs.~(27)--(29).
\\

\end{longtable}
\endgroup

\section{Hyperparameters}\label{app:hyper}

\begin{table}[h]
\centering
\begingroup
\setlength{\tabcolsep}{5pt}
\renewcommand{\arraystretch}{1.15}

\caption{Hyperparameter configurations used for MNIST, Reuters-10k, and HHAR.}
\label{tab:hyperparameters}

\begin{tabularx}{\textwidth}{
    @{}
    >{\raggedright\arraybackslash}X
    >{\centering\arraybackslash}p{0.19\textwidth}
    >{\centering\arraybackslash}p{0.19\textwidth}
    >{\centering\arraybackslash}p{0.19\textwidth}
    @{}
}
\toprule
Configuration key & MNIST & Reuters-10k & HHAR \\
\midrule

\multicolumn{4}{@{}l}{\textit{Data and model}} \\
\addlinespace[2pt]
Input dimension
    & $784$ & $2{,}000$ & $561$ \\
Number of clusters
    & $10$ & $4$ & $6$ \\
Encoder/decoder hidden dimensions
    & $(500,500,2000)$ & $(500,500,2000)$ & $(500,500,2000)$ \\
Latent dimensions
    & $10$ & $10$ & $10$ \\
$\alpha$
    & n/a & $1$ & $5$ \\

\addlinespace[5pt]
\multicolumn{4}{@{}l}{\textit{Training}} \\
\addlinespace[2pt]
Training epochs
    & $100$ & $15$ & $120$ \\
Batch size
    & $512$ & $100$ & $100$ \\

\addlinespace[5pt]
\multicolumn{4}{@{}l}{\textit{Optimization}} \\
\addlinespace[2pt]
VAE learning rate (LR)
    & $2\times10^{-3}$ & $2\times10^{-3}$ & $2\times10^{-3}$ \\
GMM LR
    & $2\times10^{-3}$ & $2\times10^{-3}$ & $2\times10^{-5}$ \\
LR decay interval (epochs)
    & $10$ & $5$ & $10$ \\
VAE LR decay factor
    & $0.9$ & $0.5$ & $0.9$ \\
GMM LR decay factor
    & $0.9$ & $0.5$ & $0.9$ \\
\bottomrule
\end{tabularx}
\endgroup
\end{table}

\FloatBarrier

\section{Min./Max.: Accuracy and Macro $F_1$}\label{app_add_re}

\begingroup
\setlength{\tabcolsep}{4.5pt}
\renewcommand{\arraystretch}{1.05}
\setlength{\LTpre}{4pt}
\setlength{\LTpost}{0pt}

\begin{longtable}{@{}l c l rr rr@{}}

\caption{Observed minimum and maximum final clustering performance over ten
seeds for every dataset, pretraining budget, and kernel.}
\label{tab:app_performance_ranges}\\

\toprule
& & & \multicolumn{2}{c}{ACC} & \multicolumn{2}{c}{Macro $F_1$} \\
\cmidrule(lr){4-5}\cmidrule(lr){6-7}
Dataset & $P$ & Kernel & Min. & Max. & Min. & Max. \\
\midrule
\endfirsthead

\toprule
& & & \multicolumn{2}{c}{ACC} & \multicolumn{2}{c}{Macro $F_1$} \\
\cmidrule(lr){4-5}\cmidrule(lr){6-7}
Dataset & $P$ & Kernel & Min. & Max. & Min. & Max. \\
\midrule
\endhead

\midrule
\multicolumn{7}{r}{\footnotesize Continued on the next page.}\\
\endfoot

\bottomrule
\endlastfoot

MNIST & 1
& \textsc{STR} & $0.3111$ & $0.6678$ & $0.2269$ & $0.5668$ \\
& & \textsc{AN}  & $0.1125$ & $0.5961$ & $0.0202$ & $0.5351$ \\
& & \textsc{AM}  & $0.1125$ & $0.5721$ & $0.0202$ & $0.4918$ \\
& & \textsc{GM}  & $0.1125$ & $0.6132$ & $0.0202$ & $0.5551$ \\
\addlinespace[2pt]

MNIST & 10
& \textsc{STR} & $0.7009$ & $0.8063$ & $0.6844$ & $0.7997$ \\
& & \textsc{AN}  & $0.7019$ & $0.8085$ & $0.6829$ & $0.8016$ \\
& & \textsc{AM}  & $0.6961$ & $0.8090$ & $0.6844$ & $0.8023$ \\
& & \textsc{GM}  & $0.7018$ & $0.8072$ & $0.6834$ & $0.8004$ \\
\addlinespace[2pt]

MNIST & 50
& \textsc{STR} & $0.7333$ & $0.8304$ & $0.7136$ & $0.8000$ \\
& & \textsc{AN}  & $0.7367$ & $0.8260$ & $0.7172$ & $0.7995$ \\
& & \textsc{AM}  & $0.7380$ & $0.8262$ & $0.7181$ & $0.8010$ \\
& & \textsc{GM}  & $0.7363$ & $0.8289$ & $0.7165$ & $0.7993$ \\
\addlinespace[2pt]

MNIST & 300
& \textsc{STR} & $0.7328$ & $0.9502$ & $0.7149$ & $0.9501$ \\
& & \textsc{AN}  & $0.7384$ & $0.9533$ & $0.7203$ & $0.9531$ \\
& & \textsc{AM}  & $0.7371$ & $0.9515$ & $0.7191$ & $0.9513$ \\
& & \textsc{GM}  & $0.7354$ & $0.9520$ & $0.7178$ & $0.9519$ \\

\addlinespace[5pt]
Reuters-10k & 1
& \textsc{STR} & $0.3595$ & $0.6231$ & $0.1506$ & $0.5255$ \\
& & \textsc{AN}  & $0.3358$ & $0.6033$ & $0.1261$ & $0.4239$ \\
& & \textsc{AM}  & $0.3493$ & $0.5675$ & $0.1294$ & $0.4322$ \\
& & \textsc{GM}  & $0.3277$ & $0.5426$ & $0.1249$ & $0.4393$ \\
\addlinespace[2pt]

Reuters-10k & 10
& \textsc{STR} & $0.5173$ & $0.6672$ & $0.4165$ & $0.6270$ \\
& & \textsc{AN}  & $0.5202$ & $0.6728$ & $0.4217$ & $0.6332$ \\
& & \textsc{AM}  & $0.5154$ & $0.6709$ & $0.4196$ & $0.6319$ \\
& & \textsc{GM}  & $0.5248$ & $0.6690$ & $0.4261$ & $0.6295$ \\
\addlinespace[2pt]

Reuters-10k & 50
& \textsc{STR} & $0.5314$ & $0.6988$ & $0.4517$ & $0.6296$ \\
& & \textsc{AN}  & $0.5322$ & $0.6994$ & $0.4540$ & $0.6331$ \\
& & \textsc{AM}  & $0.4312$ & $0.7012$ & $0.1506$ & $0.6352$ \\
& & \textsc{GM}  & $0.5285$ & $0.6999$ & $0.4485$ & $0.6366$ \\
\addlinespace[2pt]

Reuters-10k & 300
& \textsc{STR} & $0.4818$ & $0.6988$ & $0.4543$ & $0.6333$ \\
& & \textsc{AN}  & $0.4886$ & $0.7018$ & $0.4499$ & $0.6363$ \\
& & \textsc{AM}  & $0.4312$ & $0.7036$ & $0.1506$ & $0.6372$ \\
& & \textsc{GM}  & $0.4859$ & $0.6997$ & $0.4557$ & $0.6342$ \\

\addlinespace[5pt]
HHAR & 1
& \textsc{STR} & $0.1888$ & $0.4878$ & $0.0529$ & $0.3212$ \\
& & \textsc{AN}  & $0.1888$ & $0.1954$ & $0.0529$ & $0.0647$ \\
& & \textsc{AM}  & $0.1888$ & $0.2140$ & $0.0529$ & $0.0927$ \\
& & \textsc{GM}  & $0.1888$ & $0.3558$ & $0.0529$ & $0.1754$ \\
\addlinespace[2pt]

HHAR & 10
& \textsc{STR} & $0.3368$ & $0.5841$ & $0.1754$ & $0.5371$ \\
& & \textsc{AN}  & $0.1888$ & $0.4844$ & $0.0529$ & $0.3690$ \\
& & \textsc{AM}  & $0.1888$ & $0.3982$ & $0.0529$ & $0.2700$ \\
& & \textsc{GM}  & $0.1888$ & $0.5035$ & $0.0529$ & $0.3389$ \\
\addlinespace[2pt]

HHAR & 50
& \textsc{STR} & $0.5469$ & $0.7990$ & $0.5254$ & $0.7947$ \\
& & \textsc{AN}  & $0.5447$ & $0.8189$ & $0.5004$ & $0.8164$ \\
& & \textsc{AM}  & $0.5502$ & $0.8213$ & $0.5270$ & $0.8186$ \\
& & \textsc{GM}  & $0.5506$ & $0.8058$ & $0.5261$ & $0.8024$ \\
\addlinespace[2pt]

HHAR & 300
& \textsc{STR} & $0.5802$ & $0.8068$ & $0.5293$ & $0.8041$ \\
& & \textsc{AN}  & $0.5890$ & $0.8048$ & $0.5250$ & $0.8020$ \\
& & \textsc{AM}  & $0.5866$ & $0.8053$ & $0.5257$ & $0.8028$ \\
& & \textsc{GM}  & $0.5760$ & $0.8060$ & $0.5278$ & $0.8036$ \\

\end{longtable}
\endgroup

\end{document}